\documentclass[10pt,twocolumn,letterpaper]{article}
\usepackage[T1]{fontenc}
\usepackage[pagenumbers]{cvpr}

\usepackage{amsmath,amsfonts,bm}

\def\eqref#1{equation~\ref{#1}}

\def\1{\bm{1}}

\DeclareMathAlphabet{\mathsfit}{\encodingdefault}{\sfdefault}{m}{sl}
\SetMathAlphabet{\mathsfit}{bold}{\encodingdefault}{\sfdefault}{bx}{n}

\newcommand{\Cgen}{C_{\mathrm{g}}}
\newcommand{\Csrc}{C_{\mathrm{s}}}
\newcommand{\qinit}{q_{\mathrm{init}}}
\newcommand{\ngen}{n_{\mathrm{g}}}

\usepackage{float}
\usepackage{placeins}
\usepackage{cuted}
\usepackage{graphicx}
\usepackage{subcaption}
\usepackage{booktabs}
\usepackage{colortbl}
\usepackage{tabularx}
\usepackage{pifont}
\usepackage{needspace}
\usepackage{algorithm}
\usepackage{algpseudocode}
\algrenewcommand\algorithmicrequire{\textbf{Input:}}
\usepackage[normalem]{ulem}

\definecolor{dkgreencolor}{rgb}{0,0.45,0.20}

\definecolor{dkpurplecolor}{rgb}{0.50,0.12,0.65}

\definecolor{dkorangecolor}{HTML}{9C4F13}

\usepackage{tikz}
\usetikzlibrary{arrows.meta,calc,positioning}
\definecolor{cvprblue}{rgb}{0.21,0.49,0.74}
\usepackage{titletoc}  
\usepackage[pagebackref,breaklinks,colorlinks,allcolors=cvprblue]{hyperref}
\makeatletter
\newcommand{\blfootnote}[1]{%
  \begingroup
  \renewcommand{\thefootnote}{}%
  \let\@footnotetext\H@@footnotetext 
  \footnotetext{#1}%
  \endgroup
}
\makeatother
\definecolor{spatialrow}{HTML}{D9E5F7}
\definecolor{temporalrow}{HTML}{F7D9D9}
\definecolor{combinedrow}{HTML}{E4D9F2}
\definecolor{spatialmark}{HTML}{50739B}
\definecolor{temporalmark}{HTML}{A46C73}
\DeclareRobustCommand{\rowlegend}[2]{{\setlength{\fboxsep}{1pt}\colorbox{#1}{#2}}}
\newcommand{\spatialcheck}{\textcolor{spatialmark}{\ding{51}}}

\newcommand{\temporalcheck}{\textcolor{temporalmark}{\ding{51}}}
\newcommand{\nocheck}{\textcolor{black!40}{\ding{55}}}
\newcommand{\ours}{SLICE}
\makeatletter
\providecommand{\@LN@col}[1]{}
\makeatother
\DeclareRobustCommand{\dropped}[1]{\bgroup\markoverwith{\textcolor{red}{\rule[0.5ex]{2pt}{0.6pt}}}\ULon{#1}}
\DeclareRobustCommand{\dkgreendel}[1]{\bgroup\color{dkgreencolor}\markoverwith{\textcolor{dkgreencolor}{\rule[0.5ex]{2pt}{0.6pt}}}\ULon{#1}}
\newsavebox{\dkgreendelsave}

\DeclareRobustCommand{\dkpurpledel}[1]{\bgroup\color{dkpurplecolor}\markoverwith{\textcolor{dkpurplecolor}{\rule[0.5ex]{2pt}{0.6pt}}}\ULon{#1}}
\newsavebox{\dkpurpledelsave}
\DeclareRobustCommand{\dkpurpledelbox}[1]{{\color{dkpurplecolor}\sbox{\dkpurpledelsave}{#1}\rlap{\usebox{\dkpurpledelsave}}\rule[0.5ex]{\wd\dkpurpledelsave}{0.6pt}}}
\DeclareRobustCommand{\dkdel}[1]{\bgroup\color{red}\markoverwith{\textcolor{red}{\rule[0.5ex]{2pt}{0.6pt}}}\ULon{#1}}
\newsavebox{\dkdelsave}
\DeclareRobustCommand{\dkdelbox}[1]{{\color{red}\sbox{\dkdelsave}{#1}\rlap{\usebox{\dkdelsave}}\rule[0.5ex]{\wd\dkdelsave}{0.6pt}}}
\definecolor{dktealcolor}{rgb}{0,0.45,0.45}

\DeclareRobustCommand{\dktealdel}[1]{\bgroup\color{dktealcolor}\markoverwith{\textcolor{dktealcolor}{\rule[0.5ex]{2pt}{0.6pt}}}\ULon{#1}}
\newsavebox{\dktealdelsave}
\DeclareRobustCommand{\dktealdelbox}[1]{{\color{dktealcolor}\sbox{\dktealdelsave}{#1}\rlap{\usebox{\dktealdelsave}}\rule[0.5ex]{\wd\dktealdelsave}{0.6pt}}}
\definecolor{dkbrowncolor}{rgb}{0.45,0.25,0.10}

\DeclareRobustCommand{\dkbrowndel}[1]{\bgroup\color{dkbrowncolor}\markoverwith{\textcolor{dkbrowncolor}{\rule[0.5ex]{2pt}{0.6pt}}}\ULon{#1}}
\newsavebox{\dkbrowndelsave}
\DeclareRobustCommand{\dkbrowndelbox}[1]{{\color{dkbrowncolor}\sbox{\dkbrowndelsave}{#1}\rlap{\usebox{\dkbrowndelsave}}\rule[0.5ex]{\wd\dkbrowndelsave}{0.6pt}}}
\DeclareRobustCommand{\dkbluedel}[1]{\bgroup\color{blue}\markoverwith{\textcolor{blue}{\rule[0.5ex]{2pt}{0.6pt}}}\ULon{#1}}
\newsavebox{\dkbluedelsave}
\DeclareRobustCommand{\dkbluedelbox}[1]{{\color{blue}\sbox{\dkbluedelsave}{#1}\rlap{\usebox{\dkbluedelsave}}\rule[0.5ex]{\wd\dkbluedelsave}{0.6pt}}}
\newsavebox{\dropbox}

\renewcommand{\dbltopfraction}{0.95}
\renewcommand{\topfraction}{0.95}

\renewcommand{\textfraction}{0.08}
\renewcommand{\floatpagefraction}{0.80}
\renewcommand{\dblfloatpagefraction}{0.80}

\def\confName{CVPR}
\def\confYear{2027}
\title{Edit What Matters: Context-Aware Sparse Inference for Visual Editing}
\author{%
  Daneul Kim\textsuperscript{1,2,\S}\enspace
  Masato Ishii\textsuperscript{2}\enspace
  Akio Hayakawa\textsuperscript{2}\enspace
  Takashi Shibuya\textsuperscript{2}\enspace
  Jaesik Park\textsuperscript{1}\enspace
  Yuki Mitsufuji\textsuperscript{2}\\
  \textsuperscript{1}\,Seoul National University\qquad
  \textsuperscript{2}\,Sony Group Corporation%
}
\hypersetup{
  pdftitle={\thetitle},
  pdfauthor={Daneul Kim, Masato Ishii, Akio Hayakawa, Takashi Shibuya, Jaesik Park, Yuki Mitsufuji}
}

\begin{document}
\raggedbottom
\twocolumn[{%
\renewcommand\twocolumn[1][]{#1}%
\maketitle
\begingroup
\centering
\captionsetup{hypcap=false}
\includegraphics[width=\linewidth]{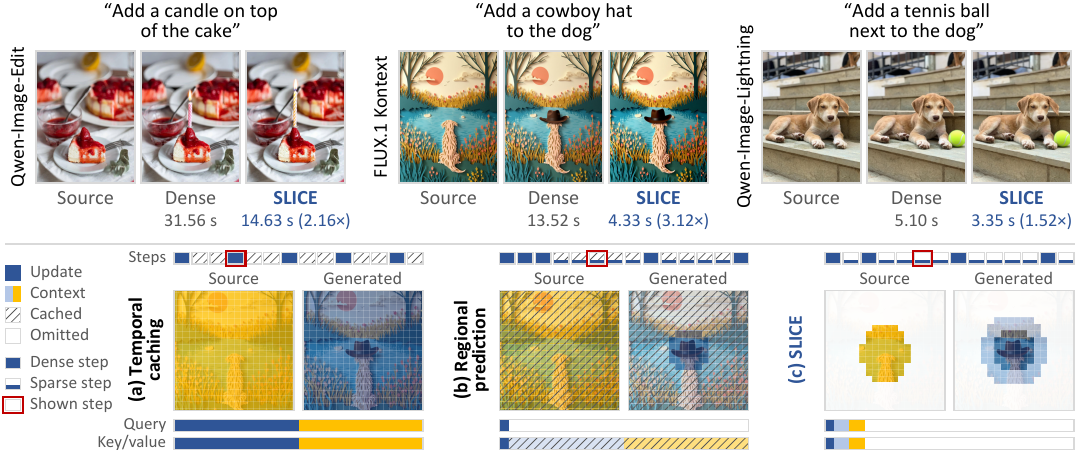}
\captionof{figure}{\textbf{Sparse image editing.}
The top row shows edits by three editors.
The bottom row compares (a) temporal caching, (b) regional prediction, and (c) \ours{}.
The bars show the image tokens in the query and key/value sequences at the marked denoising step.}
\label{fig:teaser}
\captionsetup{hypcap=false}
\par\vspace{12pt}
\endgroup
}]
\blfootnote{\hspace{-2em}$^\S$\,\begin{tabular}[t]{@{}l@{}}
  Work done during internship at Sony Group Corporation.\\
  Project Page : \href{https://carpedkm.github.io/projects/slice/index.html}{Link}
\end{tabular}}

\begin{abstract}
Pretrained image editors process every image token at every denoising step.
As a result, a local edit costs as much as a full redraw.
We present \textbf{\ours{}} (Sparse Localized Inference for Context-Aware Editing), which runs the editor only on the tokens selected for an edit and their context, without retraining the editor or changing the number of steps.
A single edit evaluation selects these tokens by comparing the predicted velocity with the velocity that would exactly reconstruct the source image, then discounting differences that would occur without an edit or are not spatially consistent.
Since running the editor only on these tokens makes the predictions drift from those of the full editor, \ours{} inserts occasional dense evaluations of all image tokens and treats each of them as a measurement of this drift.
\ours{} reuses the measured drift as a correction for the following sparse steps, and uses the same measurement with calibrated predictors to decide when to refresh the correction and how much source context to keep.
On local edits, \ours{} achieves $2.24\times$ and $2.35\times$ H100 speedups on Qwen-Image-Edit and FLUX.1 Kontext with competitive editing quality.
The spatial savings of \ours{} complement temporal caching, and combining the two reaches $4.37\times$ on these edits.
Since \ours{} needs no retraining, sparse execution alone also applies to a four-step distilled editor and gives a further $1.66\times$ on local edits.
\end{abstract}

\begingroup
\captionsetup{skip=6pt}
\section{Introduction}
\label{sec:intro}
Instruction-based image editors built on diffusion transformers now follow free-form edit instructions with high fidelity \citep{qwenimage,fluxkontext}.
Many of these edits change only a small part of an image.
However, the editors process the full generated and source-image sequences at every denoising step.
As a result, an edit such as ``Add a cowboy hat to the dog'' (Figure~\ref{fig:teaser}) costs as much as a full redraw.
We ask whether computation can be spent only on the tokens an edit changes and the context they depend on, without changing the editor or the number of steps.

\begin{figure}[!t]
\centering
\includegraphics[width=\linewidth]{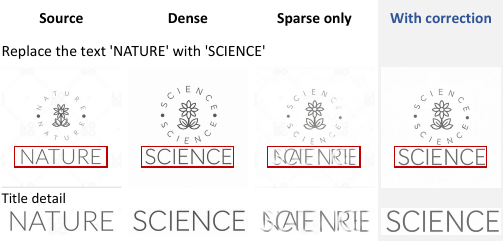}
\caption{\textbf{Velocity correction removes ghosting.}
Correction removes residual letters from the original title.}
\label{fig:correction_qualitative}
\end{figure}

Existing approaches to reduce this cost cannot fully exploit the locality of an edit.
Temporal caching~\citep{teacache,taylorseer,foca} reuses or forecasts features that change slowly across adjacent denoising steps (Figure~\ref{fig:teaser}(a)).
Since every recomputed step still processes all image tokens, these savings do not grow when an edit is local.
Regional prediction~\citep{regione,spotedit} computes queries only at selected positions, and these queries still attend to every image token through keys and values cached at earlier steps (Figure~\ref{fig:teaser}(b)).
The key/value sequence therefore stays at full length, which limits the savings for local edits.
To exploit this locality, we remove non-selected tokens of both the generated and source images from the transformer input (Figure~\ref{fig:teaser}(c)).
This \emph{sparse execution} shortens both the query and key/value sequences, which further lowers the cost of each evaluation.
On the other hand, sparse execution raises the following two problems.

First, how do we find the tokens that an edit changes?
Comparing the editor's initial prediction with the source image is not enough, because an editor does not reproduce an image exactly.
Even with a prompt such as ``preserve the input image exactly'', the editor makes small changes across the whole image.
Separating these changes with a second, no-edit evaluation would double the cost of the selection.
We instead estimate them from the source image with a regression model fitted on other images, subtract them, and keep spatially consistent differences, which requires only a single evaluation.
Around the tokens found in this way, we also keep nearby tokens of both the generated and source images as context.

\begin{figure}[t]
 \centering
 \includegraphics[width=\linewidth]{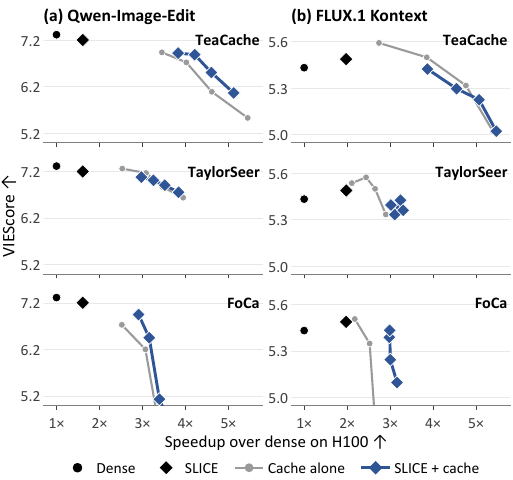}
 \caption{\textbf{Speed--quality trade-offs on all edits.}
Each panel compares one temporal cache alone (gray) with \ours{} on that cache (blue).
Curves sweep the cache's own threshold or interval (Appendix~\ref{app:baseline_judge}), and upper right is better.}
 \label{fig:local_frontier}
\end{figure}

Second, how do we keep sparse predictions close to dense ones?
Removing tokens makes sparse predictions drift from those of the full editor, and the drift accumulates across denoising steps, resulting in ghosting or other artifacts (Figure~\ref{fig:correction_qualitative}).
Unlike regional prediction methods, which use dense computation to refresh cached features~\citep{spotedit}, we use occasional dense evaluations to correct this drift.
Each dense evaluation measures the difference between the dense and sparse predictions, and we add this difference to the following sparse predictions as a velocity correction.
The same measurement also decides when to run the next dense evaluation and how much source context to keep.
As a result, we run dense evaluations only when needed and keep only the source context that each edit requires, without additional evaluations for these decisions.

We introduce our method \ours{} (Sparse Localized Inference for Context-Aware Editing) and make three contributions as follows:

\begin{itemize}
  \setlength{\itemsep}{2pt}
  \setlength{\parsep}{0pt}
  \item \textbf{Single-pass token selection for sparse execution.}
  A single edit evaluation selects the tokens to update and the context they attend to, which shortens both the query and key/value sequences.
  \item \textbf{Dense-evaluation-guided velocity correction and online control.} Each dense evaluation measures the drift, which corrects the following sparse predictions and decides when to measure again and how much source context to keep.
  \item \textbf{Efficient and complementary acceleration.}
  Experiments on Qwen-Image-Edit and FLUX.1 Kontext show that \ours{} speeds up local edits by $2.24\times$ and $2.35\times$ with competitive quality (Table~\ref{tab:efficiency_overview}), and by $1.66\times$ on a four-step distilled editor. Combining \ours{} with temporal caching gives further speedups (Figure~\ref{fig:local_frontier}).
\end{itemize}

\begin{figure*}[t]
 \centering
 \includegraphics[width=\linewidth]{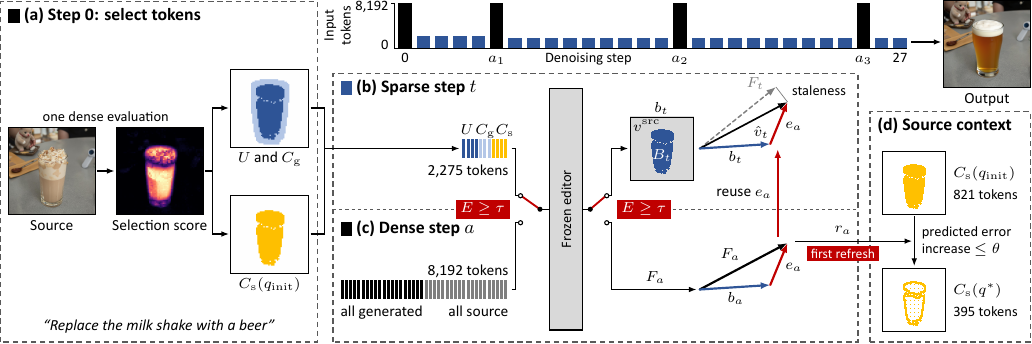}
 \caption{\textbf{\ours{} on one edit.}
(a) One dense evaluation at step 0 selects update tokens $U$, generated context $\Cgen$, and source context $\Csrc(\qinit)$.
(b) A sparse step runs the frozen editor on these tokens. Its result $b_t$ plus the velocity correction $e_a$ gives the solver velocity $\widehat v_t$.
(c) When accumulated staleness $E$ reaches $\tau$, the switches route an extra dense evaluation at the same state, which measures a new correction.
(d) The first dense refresh also chooses the source context from its measured error $r_a$.
The top row shows input image tokens at each dense (\textbf{black}) and sparse (\textbf{\textcolor{blue}{blue}}) step of this FLUX.1 Kontext edit.}
 \label{fig:pipeline}
\end{figure*}

\section{Related Work}
\label{sec:related}

\paragraph{Image editing and step reduction.}
Image editing methods either learn to follow edit instructions~\citep{instructpix2pix,smartedit} or steer generation through attention~\citep{prompt2prompt}, masks~\citep{diffedit}, or score differences~\citep{dds}.
The recent instruction-based editors that we accelerate process all generated and source-image tokens at every step~\citep{qwenimage,fluxkontext}, regardless of how local the edit is.
Distillation reduces the number of steps~\citep{progressive_distillation,add,dmd,dmd2,qwenimagelightning}, and is complementary to our per-step savings (Section~\ref{sec:cache_composition}).

\paragraph{Spatial and temporal acceleration.}
Spatial methods concentrate computation on selected positions by routing, merging, or pruning tokens~\citep{ras,tread,sparsedit,tomesd,toma,eedit}, and source-context methods prune source-image (reference) tokens or train with token dropping~\citep{topi,sparsecontext}.
However, token merging gains little speed on the editors we study (ToMA in Table~\ref{tab:efficiency_overview}), and token routing and dropping require training~\citep{tread,sparsecontext}.
Temporal methods reuse or forecast slowly changing features across adjacent steps~\citep{deepcache,fora,deltadit,teacache,toca,taylorseer,foca}.
RAS and ToCa combine selective computation with this reuse~\citep{ras,toca}, and EEdit adds inversion-step skipping~\citep{eedit}.

\paragraph{Region-aware editing.}
Regional prediction methods such as SpotEdit and RegionE combine spatial selection with temporal caching~\citep{spotedit,regione}.
After several dense steps, these methods select the edited positions by comparing a one-step estimate of the output with the source image.
They then compute queries only at the selected positions and reuse cached keys and values for the others.
Their attention cost therefore stays tied to the whole image.
SpecEdit~\citep{specedit} locates the edit with a separate low-resolution denoising run and keeps the remaining tokens at a coarse resolution.
\ours{} instead selects tokens at the first denoising step and removes non-selected generated and source tokens without retraining the editor, which shortens keys and values as well as queries.
VeloEdit~\citep{veloedit} uses the difference between the edit velocity and the velocity that reconstructs the source to keep unedited regions consistent.
The selection of \ours{} builds on this difference to decide which tokens to compute, and therefore needs a cleaner signal that keeps the token sets compact (Section~\ref{sec:corrected_edit_evidence}).
Standalone \ours{} is purely spatial and can therefore be combined with temporal caching.

\section{Single-Pass Token Selection and Sparse Execution}
\label{sec:problem}
\label{sec:prelim}
\label{sec:method}
\label{sec:method_overview}

In this section, we first give an overview of \ours{}, and then describe how \ours{} selects tokens (Section~\ref{sec:corrected_edit_evidence}) and runs the editor on them (Section~\ref{sec:compact_execution}).
Our goal is to run a pretrained editor only on the tokens that an edit needs (Figure~\ref{fig:pipeline}).
To achieve this, \ours{} first looks at one editor prediction at the first denoising step (step 0) and selects three sets of tokens with different roles.
All other image tokens are removed from sparse evaluations.
\begin{itemize}
  \setlength{\itemsep}{2pt}
  \setlength{\parsep}{0pt}
  \item \emph{Update tokens} $U$ are the positions in the generated image selected for the edit. The editor predicts velocities that update the latent only at these positions, and elsewhere the latent follows a path that reconstructs the source image, plus a correction (Section~\ref{sec:velocity_correction}).
  \item \emph{Generated context} $\Cgen$ consists of positions around $U$ in the generated image that are not updated but still enter the transformer, which gives the update tokens a coherent neighborhood through attention.
  \item \emph{Source context} $\Csrc$ consists of source-image positions kept as conditioning, which keeps the edit consistent with the source image, for example by preserving identity or the background behind a removed object.
\end{itemize}

Each later denoising step is sparse or dense.
A sparse step runs the editor only on $U$, $\Cgen$, and $\Csrc$.
Since sparse predictions drift from dense ones, occasional dense steps run the full editor to measure this drift and store a correction (Section~\ref{sec:velocity_correction}).
The token roles stay fixed through denoising, and only the amount of source context may be reduced, once and early (Section~\ref{sec:online_source_context_selection}).

\paragraph{Notation.}
Let $z_t\in\mathbb R^{N\times d}$ be the generated latent at noise level $\sigma_t$, where $N$ is the number of generated tokens, and let $z_{\mathrm{src}}$ be the source latent.
We call $|U|/N$ the \emph{update ratio}.
A dense step uses the velocity $F_t(z_t)$ predicted by the full editor with guidance and, with $h_t=\sigma_{t+1}-\sigma_t$, updates the latent as $z_{t+1}=z_t+h_tF_t(z_t)$.
If the editor only reconstructed the source image, the latent would follow a fixed path determined by $z_{\mathrm{src}}$ and the initial noise $\epsilon$, which we call the \emph{analytic source trajectory},
\begin{equation}
 a_t=\sigma_t\epsilon+(1-\sigma_t)z_{\mathrm{src}},
 \qquad v_t^{\mathrm{src}}=(a_{t+1}-a_t)/h_t,
 \label{eq:source_trajectory}
\end{equation}
where $a_t$ is the point on this path at noise level $\sigma_t$ and $v_t^{\mathrm{src}}$ is the \emph{analytic source velocity}.

A sparse evaluation takes only $\ngen=|U|+|\Cgen|$ generated tokens and a subset $\Csrc(q)\subseteq\Csrc$ of the source context.
The context level $q\in\{1,\tfrac12,\tfrac14,\tfrac1{16}\}$ sets this subset, from the whole initially selected set at $q=1$, which we call \emph{full source context}, to progressively coarser subsets.
Fewer source tokens make sparse evaluations cheaper but less accurate (Section~\ref{sec:decision_motivation}).
Sparse evaluations start from the initial context level $\qinit=\tfrac12$.

\begin{figure}[!t]
 \centering
 \includegraphics[width=\linewidth]{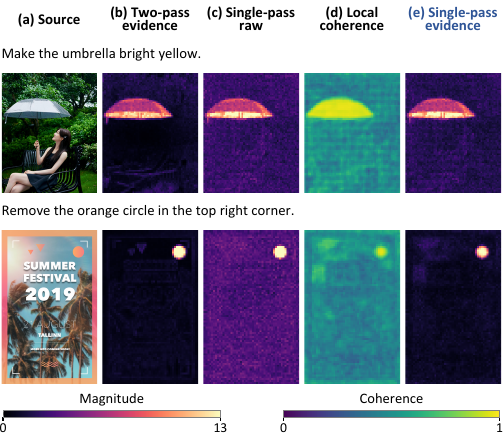}
 \caption{\textbf{Spatial coherence of edit evidence.}
Coherence suppresses inconsistent background responses in step-0 Qwen predictions, before residual regression.}
 \label{fig:velocity_delta_correction}
\end{figure}

\subsection{Single-Pass Token Selection}
\label{sec:naive_sparse_failure}
\label{sec:corrected_edit_evidence}
We select the token sets $U$, $\Cgen$, and $\Csrc$ from the dense evaluation at step 0, which also provides the first solver update.

\paragraph{Edit evidence.}
Let $V^{\mathrm{edit}}=F_0(z_0)$ denote the dense edit velocity at step 0, and let $V^{\mathrm{src}}$ denote the analytic source velocity $v_0^{\mathrm{src}}$ in the guidance convention of $F_0$ (Appendix~\ref{app:online_method}).
Their difference $\delta_i=V_i^{\mathrm{edit}}-V_i^{\mathrm{src}}$ for token $i$ is large where the edit acts.
However, since the editor does not reproduce the source exactly even without an edit, $\delta_i$ also contains small reconstruction changes across the image.
One way to remove these changes is a no-edit reference, an additional evaluation with a preservation prompt, which contains the same reconstruction changes.
Subtracting the reference response leaves clean two-pass evidence (Figure~\ref{fig:velocity_delta_correction}(b)).
Without this second evaluation, the raw magnitude $\|\delta_i\|_2$ is noisy (Figure~\ref{fig:velocity_delta_correction}(c)), and thresholding this difference directly, as in VeloEdit~\citep{veloedit}, can select tokens far from the edit and waste computation on them.
\ours{} therefore improves this difference in two ways, by predicting and subtracting the no-edit response and by weighting the remaining differences by spatial coherence.

\begin{figure}[!t]
\centering
\includegraphics[width=\linewidth]{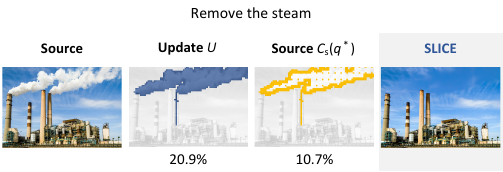}
\caption{\textbf{Selected update and source context tokens.}
Blue marks $U$. Gold marks the retained source context $\Csrc(q^*)$.
Percentages use the full generated and source token grids, respectively.}
\label{fig:prediction_regions}
\end{figure}

\paragraph{No-edit response.}
We predict the no-edit response $\widehat R_i$ with an affine model of the source latents, fitted on no-edit evaluations of calibration images (Section~\ref{sec:calibration}).
The initial edit velocity then adapts the prediction to each image (See Appendix~\ref{app:online_method} for details).
Subtracting $\widehat R_i$ gives the residual
\begin{equation}
 \widetilde\delta_i=\delta_i-\lambda\widehat R_i,
 \label{eq:single_pass_residual}
\end{equation}
where $\lambda\in[0,1]$ is a strength fitted for each editor on the calibration images.

\paragraph{Spatial coherence.}
Changes that remain outside the edit point in inconsistent directions, whereas an edit changes a connected region consistently.
We measure this local directional agreement as $c_i$ and weight $\|\widetilde\delta_i\|_2$ by the agreement to obtain the selection score $D_i$ (Figure~\ref{fig:velocity_delta_correction}(d)),
\begin{equation}
 c_i=\frac{\|\mathcal B(\widetilde\delta)_i\|_2}{\mathcal B(\|\widetilde\delta\|_2)_i},\qquad D_i=\|\widetilde\delta_i\|_2\,c_i^{\kappa s},
 \label{eq:selection_score}
\end{equation}
where $\mathcal B$ is a $3\times3$ local average, and $c_i$ approaches one where neighboring residuals align.
The exponent combines a fixed coefficient $\kappa$ with the directional inconsistency $s$ of the image, which strengthens the weighting when responses are scattered (Appendix~\ref{app:online_method} gives $s$ and the numerical floors).
Even on the raw difference, this weighting removes most scattered background responses (Figure~\ref{fig:velocity_delta_correction}(e)).

\paragraph{Token sets.}
We select $U$ by thresholding $D$ with the triangle threshold~\citep{zack1977triangle}, a standard histogram threshold for skewed distributions, followed by dilations.
We then grow $\Cgen$ from the boundary of $U$ and take $\Csrc$ from the aligned neighborhood of $U$ in the source image (Figure~\ref{fig:prediction_regions}, Appendix~\ref{app:online_method}).

\subsection{Sparse Evaluation and Base Velocity}
\label{sec:compact_execution}
We gather the update tokens and context tokens from the latents into one short sequence,
\begin{equation}
 X_t^{\mathrm{img}}=[z_t[U],z_t[\Cgen],z_{\mathrm{src}}[\Csrc(q)]],
 \label{eq:sparse_image_sequence}
\end{equation}
where $x[S]$ denotes the entries of $x$ at the token positions in $S$.
This sequence enters the transformer's input projection in place of the full image sequences, and every block therefore runs on the short sequence.
The tokens keep their original spatial coordinates, which lets attention place them correctly.
The output head emits velocities only for $U$, and we write this sparse output as $B_t^q(z_t)$.
The solver, however, needs a velocity at every latent position.
Positions outside $U$ take the analytic source velocity of Eq.~\ref{eq:source_trajectory} and move as if the image were only being reconstructed, which gives the full-latent base velocity as follows:
\begin{equation}
 b_{t,i}^{q}=\begin{cases}
 B_{t,i}^{q}(z_t),&i\in U,\\
 v_{t,i}^{\mathrm{src}},&i\notin U.
 \end{cases}
 \label{eq:observer_base_velocity}
\end{equation}

\begin{figure}[!t]
 \centering
 \includegraphics[width=\linewidth]{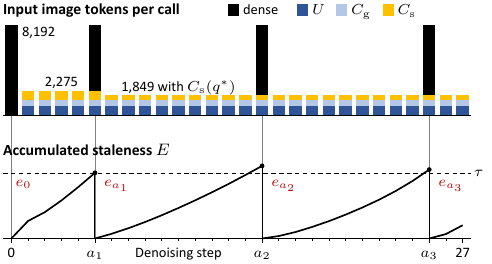}
 \caption{\textbf{One edit over 28 steps.}
The same edit as Figure~\ref{fig:pipeline}.
Predicted staleness accumulates until $E\geq\tau$, which triggers a dense evaluation and resets $E$.
Red labels name the correction used in each interval.}
 \label{fig:edit_trace}
\end{figure}

\section{Correction with Dense Evaluations}
\label{sec:temporal_compact_error}
\label{sec:token_sparse_denoising}
Sparse execution saves computation but introduces error.
We first examine what this error depends on (Section~\ref{sec:decision_motivation}) and then describe how to correct this error (Section~\ref{sec:velocity_correction}).
Finally, an online controller decides when to refresh the correction (Section~\ref{sec:online_observation_timing}) and how much source context to keep (Section~\ref{sec:online_source_context_selection}).
Figure~\ref{fig:edit_trace} follows one edit through these decisions.

\subsection{Error and Context Sensitivity}
\label{sec:decision_motivation}
To design the online controller, we analyzed the sparse velocity error in the early denoising steps (see Appendix~\ref{app:timing_context_diagnostics} for details) and found three properties.
First, the error depends on both source context and update ratio (Figure~\ref{fig:motivation_error} in the supplement).
Neither the selected area nor the token count alone therefore predicts the error.
Second, the effect of source context on the final output is largest early in denoising and differs across edits (Figure~\ref{fig:context_need}).
Third, the dense--sparse velocity difference changes over time, and a correction measured at one step therefore becomes stale at later ones (Figure~\ref{fig:correction_value}).
The controller therefore acts on the error measured at each dense evaluation to decide when to run the next one (Section~\ref{sec:online_observation_timing}).
The first one after step 0, which we call the \emph{first dense refresh}, also decides how much source context to keep (Section~\ref{sec:online_source_context_selection}).

\subsection{Velocity Correction}
\label{sec:velocity_correction}
To keep sparse predictions close to dense ones, we use the dense--sparse difference $e_t^q=F_t(z_t)-b_t^q$ at step $t$ and context level $q$, which can be measured only at dense steps.
We reuse $e_a^{q_a}$, measured at the latest dense step $a$, as a correction for later sparse steps.
Following residual caching~\citep{easycache}, we assume that this difference changes slowly enough to be reused between dense evaluations, and the controller of Section~\ref{sec:online_observation_timing} refreshes the correction when the predicted change grows.
Using the running source context $q_t$, which can differ from $q_a$ after a context switch (Section~\ref{sec:online_source_context_selection}), the solver velocity is

\begin{equation}
 \widehat v_t=\begin{cases}
 F_t(z_t),&t\text{ is a dense step},\\
 b_t^{q_t}+e_a^{q_a},&\text{otherwise}.
 \end{cases}
 \label{eq:observer_full_state_update}
\end{equation}
Outside $U$, adding the correction to the constant analytic source velocity reproduces the latest dense velocity.
As a result, these positions also follow changes that the dense editor makes beyond the edit region instead of staying frozen to the source.
Figure~\ref{fig:correction_qualitative} shows that this correction removes the ghosting of sparse execution.

\begin{table*}[!t]
\centering
\caption{\textbf{Quality, speed and computation.}
(a) Aggregate results. (b) Results by update ratio.
VIE denotes VIEScore.
Spatial denotes token selection or merging, and Temporal denotes reuse or prediction of intermediate transformer features across denoising steps, including cached attention keys and values.
\rowlegend{spatialrow}{Blue}, \rowlegend{temporalrow}{red}, and \rowlegend{combinedrow}{purple} method cells indicate spatial, temporal, and combined acceleration. Speedup is relative to dense inference. The VIE results are the average of per-edit means over eight GPT-4o judgments.}
\label{tab:efficiency_overview}
\begin{subtable}[t]{.415\textwidth}
\centering
\caption{Aggregate results}
\label{tab:aggregate_efficiency}
\label{tab:main_viescore}
\fontsize{6.4}{8}\selectfont
\setlength{\tabcolsep}{1.4pt}
\renewcommand{\arraystretch}{1.12}
\begin{tabularx}{\linewidth}{@{}>{\raggedright\arraybackslash}X cc rrrr@{}}
\toprule
& \multicolumn{2}{c}{\textbf{Type}} & \multicolumn{4}{c}{All edits} \\
\cmidrule(lr){2-3}\cmidrule(lr){4-7}
\textbf{Method} & Spatial & Temporal & LPIPS$\downarrow$ & VIE$\uparrow$ & Speedup$\uparrow$ & TFLOPs$\downarrow$ \\
\midrule
\multicolumn{7}{l}{\textbf{Qwen-Image-Edit on GEdit-Bench}} \\
Dense~\citep{qwenimage} & \nocheck & \nocheck & 0.0000 & 7.619 & 1.00 & 10954.4 \\
\cellcolor{spatialrow}ToMA~\citep{toma} & \spatialcheck & \nocheck & 0.1727 & 7.240 & 1.10 & 9881.5 \\
\cellcolor{combinedrow}RAS~\citep{ras} & \spatialcheck & \temporalcheck & 0.0414 & 7.596 & 1.16 & 9111.7 \\
\cellcolor{combinedrow}SpotEdit~\citep{spotedit} & \spatialcheck & \temporalcheck & 0.1837 & 6.573 & 1.63 & 4853.4 \\
\cellcolor{combinedrow}RegionE~\citep{regione} & \spatialcheck & \temporalcheck & 0.0457 & 7.663 & 2.05 & 4692.4 \\
\cellcolor{combinedrow}ToCa~\citep{toca} & \spatialcheck & \temporalcheck & 0.0639 & 7.419 & 2.45 & 3661.1 \\
\cellcolor{temporalrow}FoCa~\citep{foca} & \nocheck & \temporalcheck & 0.1691 & 7.102 & 2.52 & 4311.8 \\
\cellcolor{temporalrow}TaylorSeer~\citep{taylorseer} & \nocheck & \temporalcheck & 0.0551 & 7.634 & 2.53 & 4311.8 \\
\cellcolor{temporalrow}TeaCache~\citep{teacache} & \nocheck & \temporalcheck & 0.1052 & 7.317 & 3.29 & 3139.6 \\
\midrule
\cellcolor{spatialrow}\textbf{\ours{}} & \spatialcheck & \nocheck  & 0.1295 & 7.572 & 1.61 & 6479.9 \\
\cellcolor{combinedrow}\textbf{\ours{} + FoCa} & \spatialcheck & \temporalcheck  & 0.1674 & 7.333 & 2.91 & 3557.2 \\
\cellcolor{combinedrow}\textbf{\ours{} + TaylorSeer} & \spatialcheck & \temporalcheck  & 0.1487 & 7.448 & 2.97 & 3482.5 \\
\cellcolor{combinedrow}\textbf{\ours{} + TeaCache} & \spatialcheck & \temporalcheck  & 0.1531 & 7.319 & 3.83 & 2722.7 \\
\midrule
\multicolumn{7}{l}{\textbf{FLUX.1 Kontext on KontextBench}} \\
Dense~\citep{fluxkontext} & \nocheck & \nocheck & 0.0000 & 5.707 & 1.00 & 4621.1 \\
\cellcolor{spatialrow}ToMA~\citep{toma} & \spatialcheck & \nocheck & 0.2266 & 5.639 & 1.12 & 3971.6 \\
\cellcolor{combinedrow}RAS~\citep{ras} & \spatialcheck & \temporalcheck & 0.0453 & 5.827 & 1.16 & 3769.4 \\
\cellcolor{combinedrow}SpotEdit~\citep{spotedit} & \spatialcheck & \temporalcheck & 0.0453 & 5.750 & 1.66 & 1791.0 \\
\cellcolor{temporalrow}TaylorSeer~\citep{taylorseer} & \nocheck & \temporalcheck & 0.0335 & 5.756 & 2.12 & 1822.2 \\
\cellcolor{temporalrow}FoCa~\citep{foca} & \nocheck & \temporalcheck & 0.0399 & 5.811 & 2.19 & 1822.2 \\
\cellcolor{combinedrow}RegionE~\citep{regione} & \spatialcheck & \temporalcheck & 0.0261 & 5.712 & 2.57 & 1652.0 \\
\cellcolor{combinedrow}ToCa~\citep{toca} & \spatialcheck & \temporalcheck & 0.0480 & 5.802 & 0.91 & 1712.6 \\
\cellcolor{temporalrow}TeaCache~\citep{teacache} & \nocheck & \temporalcheck & 0.0453 & 5.848 & 2.76 & 1650.7 \\
\midrule
\cellcolor{spatialrow}\textbf{\ours{}} & \spatialcheck & \nocheck  & 0.1259 & 5.684 & 1.98 & 2174.5 \\
\cellcolor{combinedrow}\textbf{\ours{} + FoCa} & \spatialcheck & \temporalcheck  & 0.1412 & 5.608 & 2.98 & 1309.6 \\
\cellcolor{combinedrow}\textbf{\ours{} + TaylorSeer} & \spatialcheck & \temporalcheck  & 0.1450 & 5.607 & 3.02 & 1259.7 \\
\cellcolor{combinedrow}\textbf{\ours{} + TeaCache} & \spatialcheck & \temporalcheck  & 0.1331 & 5.605 & 3.87 & 1085.6 \\
\bottomrule
\end{tabularx}
\end{subtable}
\hfill
\begin{subtable}[t]{.565\textwidth}
\centering
\caption{Results by update ratio}
\label{tab:main_efficiency}
\fontsize{6.4}{8}\selectfont
\setlength{\tabcolsep}{1.1pt}
\renewcommand{\arraystretch}{1.12}
\begin{tabularx}{\linewidth}{@{}>{\raggedright\arraybackslash}X rrr @{\hspace{4pt}} rrr @{\hspace{4pt}} rrr@{}}
\toprule
& \multicolumn{3}{c}{Local} & \multicolumn{3}{c}{Intermediate} & \multicolumn{3}{c}{Extensive} \\
\cmidrule(lr){2-4}\cmidrule(lr){5-7}\cmidrule(l){8-10}
\textbf{Method} & VIE$\uparrow$ & Speedup$\uparrow$ & TFLOPs$\downarrow$ & VIE$\uparrow$ & Speedup$\uparrow$ & TFLOPs$\downarrow$ & VIE$\uparrow$ & Speedup$\uparrow$ & TFLOPs$\downarrow$ \\
\midrule
\multicolumn{10}{l}{\textbf{Qwen-Image-Edit on GEdit-Bench}} \\
Dense~\citep{qwenimage}  & 7.891 & $1.00$ & 10953.2 & 7.594 & $1.00$ & 10919.8 & 7.428 & $1.00$ & 10966.7 \\
\cellcolor{spatialrow}ToMA~\citep{toma}  & 7.409 & $1.10$ & 9880.4 & 7.250 & $1.10$ & 9851.3 & 7.113 & $1.10$ & 9892.3 \\
\cellcolor{combinedrow}RAS~\citep{ras}  & 7.814 & $1.16$ & 9110.5 & 7.492 & $1.16$ & 9082.8 & 7.470 & $1.17$ & 9122.1 \\
\cellcolor{combinedrow}SpotEdit~\citep{spotedit}  & 7.432 & $1.76$ & 4247.6 & 6.283 & $1.65$ & 4770.2 & 6.037 & $1.54$ & 5325.4 \\
\cellcolor{combinedrow}RegionE~\citep{regione}  & 7.897 & $2.17$ & 4336.2 & 7.688 & $2.07$ & 4617.0 & 7.483 & $1.96$ & 4978.6 \\
\cellcolor{combinedrow}ToCa~\citep{toca}  & 7.651 & $2.45$ & 3660.8 & 7.371 & $2.45$ & 3649.7 & 7.265 & $2.45$ & 3665.2 \\
\cellcolor{temporalrow}FoCa~\citep{foca}  & 7.381 & $2.52$ & 4311.3 & 7.026 & $2.52$ & 4298.2 & 6.922 & $2.52$ & 4316.6 \\
\cellcolor{temporalrow}TaylorSeer~\citep{taylorseer}  & 7.961 & $2.53$ & 4311.3 & 7.625 & $2.53$ & 4298.2 & 7.397 & $2.53$ & 4316.6 \\
\cellcolor{temporalrow}TeaCache~\citep{teacache}  & 7.613 & $3.29$ & 3139.2 & 7.240 & $3.29$ & 3129.7 & 7.125 & $3.29$ & 3143.1 \\
\midrule
\cellcolor{spatialrow}\textbf{\ours{}}  & 7.865 & $2.24$ & 4481.4 & 7.387 & $1.76$ & 5942.7 & 7.418 & $1.31$ & 8124.3 \\
\cellcolor{combinedrow}\textbf{\ours{} + FoCa}  & 7.663 & $3.44$ & 2932.3 & 6.976 & $3.08$ & 3379.5 & 7.209 & $2.57$ & 4074.6 \\
\cellcolor{combinedrow}\textbf{\ours{} + TaylorSeer}  & 7.768 & $3.57$ & 2825.0 & 7.115 & $3.14$ & 3310.6 & 7.323 & $2.61$ & 4021.8 \\
\cellcolor{combinedrow}\textbf{\ours{} + TeaCache}  & 7.735 & $4.37$ & 2339.2 & 7.136 & $4.12$ & 2517.1 & 7.074 & $3.44$ & 3072.2 \\
\midrule
\multicolumn{10}{l}{\textbf{FLUX.1 Kontext on KontextBench}} \\
Dense~\citep{fluxkontext}  & 6.183 & $1.00$ & 4619.4 & 5.010 & $1.00$ & 4624.5 & 4.151 & $1.00$ & 4625.7 \\
\cellcolor{spatialrow}ToMA~\citep{toma}  & 6.132 & $1.12$ & 3970.2 & 4.757 & $1.12$ & 3974.4 & 4.186 & $1.12$ & 3975.5 \\
\cellcolor{combinedrow}RAS~\citep{ras}  & 6.331 & $1.16$ & 3768.0 & 5.096 & $1.17$ & 3772.2 & 4.172 & $1.16$ & 3773.2 \\
\cellcolor{combinedrow}SpotEdit~\citep{spotedit}  & 6.222 & $1.73$ & 1672.2 & 4.981 & $1.54$ & 2071.6 & 4.283 & $1.50$ & 2069.9 \\
\cellcolor{temporalrow}TaylorSeer~\citep{taylorseer}  & 6.227 & $2.12$ & 1821.5 & 5.000 & $2.12$ & 1823.5 & 4.278 & $2.12$ & 1824.0 \\
\cellcolor{temporalrow}FoCa~\citep{foca}  & 6.309 & $2.19$ & 1821.5 & 5.038 & $2.19$ & 1823.5 & 4.222 & $2.19$ & 1824.0 \\
\cellcolor{combinedrow}RegionE~\citep{regione}  & 6.234 & $2.59$ & 1636.4 & 4.913 & $2.51$ & 1708.3 & 4.041 & $2.55$ & 1668.8 \\
\cellcolor{combinedrow}ToCa~\citep{toca}  & 6.304 & $0.91$ & 1712.0 & 5.028 & $0.91$ & 1713.8 & 4.196 & $0.92$ & 1714.3 \\
\cellcolor{temporalrow}TeaCache~\citep{teacache}  & 6.293 & $2.76$ & 1650.6 & 5.284 & $2.78$ & 1645.6 & 4.301 & $2.75$ & 1656.4 \\
\midrule
\cellcolor{spatialrow}\textbf{\ours{}}  & 6.169 & $2.35$ & 1788.9 & 4.682 & $1.63$ & 2688.4 & 4.395 & $1.28$ & 3489.5 \\
\cellcolor{combinedrow}\textbf{\ours{} + FoCa}  & 6.054 & $3.27$ & 1193.1 & 4.622 & $2.70$ & 1441.0 & 4.490 & $2.27$ & 1731.7 \\
\cellcolor{combinedrow}\textbf{\ours{} + TaylorSeer}  & 6.047 & $3.34$ & 1136.1 & 4.747 & $2.71$ & 1401.7 & 4.391 & $2.25$ & 1704.7 \\
\cellcolor{combinedrow}\textbf{\ours{} + TeaCache}  & 6.074 & $4.23$ & 982.4 & 4.745 & $3.48$ & 1223.1 & 4.245 & $3.01$ & 1437.6 \\
\bottomrule
\end{tabularx}
\end{subtable}
\end{table*}

\subsection{Online Timing of Dense Evaluations}
\label{sec:online_observation_timing}
For fixed context $q$, the error that remains on $U$ after correction is exactly the change in the dense--sparse difference of Section~\ref{sec:velocity_correction}, $e_t^q[U]-e_a^q[U]$.
We call $\ell_{t,a}=\|e_t^q[U]-e_a^q[U]\|_2/\|F_t[U]\|_2$ the \emph{correction staleness}, where $F_t[U]$ is short for $F_t(z_t)[U]$.
However, measuring staleness directly requires the dense evaluation that we seek to avoid.
Following the change-based refresh criteria of adaptive caching~\citep{teacache,easycache}, we therefore estimate staleness from quantities that sparse steps already provide.
At dense step $a$, we measure relative sparse velocity error on update tokens,
\begin{equation}
 r_a=\frac{\|F_a[U]-B_a^{q_a}\|_2}{\|F_a[U]\|_2}.
 \label{eq:measured_compact_error}
\end{equation}
Subsequent sparse evaluations supply the relative velocity change $d_t=\|B_t^{q_t}-B_a^{q_a}\|_2/\|B_a^{q_a}\|_2$ without extra evaluations.
We model staleness through the measured error and the subsequent change,
\begin{equation}
 \widehat\ell_t=\exp(\alpha_0)\,r_a^{\alpha_r}d_t^{\alpha_d}n_t^{\alpha_n}(\Delta\sigma_{t,a})^{\alpha_\sigma},
 \label{eq:staleness_summary}
\end{equation}
where $n_t$ is the retained token count and $\Delta\sigma_{t,a}=\sigma_a-\sigma_t$ is the noise-level distance elapsed since step $a$.
The multiplicative form assumes that each input scales the staleness by a constant factor, and becomes linear in log space.
We therefore fit $\alpha_0$ and the exponents in log space on the calibration images, which penalizes relative errors, and fix them at inference.

We accumulate $E\leftarrow E+\widehat\ell_t$ since the latest dense evaluation.
When $E\geq\tau$ for a calibrated threshold $\tau$ (Section~\ref{sec:calibration}), a dense evaluation refreshes the correction and measurement references, then resets $E$.
Since no error has been measured before the first dense refresh, a prior calibrated on the token count replaces $r_a$ until then (Appendix~\ref{app:online_calibration}).

\subsection{Online Source Context Selection}

\label{sec:online_source_context_selection}
As suggested by the second observation in Section~\ref{sec:decision_motivation} (Figure~\ref{fig:context_need} in the supplement), \ours{} reduces source context only once, at the first dense refresh.
Similar to reference-token pruning~\citep{topi,sparsecontext}, this removes source tokens, but the amount is decided for each edit from a measured error.
Specifically, a log-linear model for each candidate level predicts the additional error that the smaller source set would introduce from $r_a$, the generated input length $\ngen$, and the noise level $\sigma_a$ at the refresh, which avoids evaluating each candidate.
Following ToMeSD~\citep{tomesd}, lower levels subsample the source tokens on fixed grids (See Appendix~\ref{app:online_calibration} for the details).

We choose the lowest level below $\qinit$ that reduces the actual token count and keeps the predicted relative increase in same-state velocity error over full source context within a threshold $\theta$.
For each editor, $\theta$ is selected among calibration-derived thresholds by comparing speed and editing quality.
We retain the chosen context for the remaining steps, or keep $\qinit$ if no candidate qualifies.
Making this decision once, after early denoising, avoids both premature pruning and repeated context changes.

\subsection{Calibration and Cache Compatibility}
\label{sec:calibration}
We fit all predictors on image--instruction pairs from AnyEdit~\citep{anyedit}, Emu Edit~\citep{emuedit}, and OmniEdit~\citep{omniedit}, which are disjoint from the benchmarks.
For each editor, the threshold $\tau$ is set so the mean number of later dense evaluations is $K$ and the actual count varies per edit.
(Details in Appendix~\ref{app:online_calibration}.)

\ours{} can be combined with temporal caching, since spatial and temporal savings are complementary.
A calibrated latency model falls back to cache-only execution whenever the savings of sparse evaluations would not cover the cost of the dense evaluations (Appendix~\ref{app:baseline_judge}).

\section{Experiments}
\label{sec:experimental_setup}

\subsection{Experimental Setup}
\label{sec:evaluation_suites}
\label{sec:baselines}
\label{sec:metrics}
\label{sec:implementation_details}
\begin{table}[!t]
\centering
\caption{\textbf{Ablation study on SLICE with Qwen-Image-Edit.} The VIE results are the average of per-edit means over eight GPT-4o judgments.}
\label{tab:current_components}
\label{tab:context_policies}
\small
\setlength{\tabcolsep}{3pt}
\renewcommand{\arraystretch}{1.08}
\begin{tabularx}{\linewidth}{@{}>{\raggedright\arraybackslash}Xcrrr@{}}
\toprule
Configuration & Timing & Speedup & LPIPS$\downarrow$ & VIE$\uparrow$\\
\midrule
Dense & -- & $1.000\times$ & $0$ & $7.619$\\
Sparse only, $q=1$ & -- & $1.440\times$ & $0.1370$ & $7.036$\\
\midrule
Full context, $q=1$ & Fixed & $1.306\times$ & $0.1108$ & $7.451$\\
Staged context & Fixed & $1.685\times$ & $0.1425$ & $7.451$\\
Half context, $q=\tfrac12$ & Online & $1.590\times$ & $0.1283$ & $7.563$\\
\rowcolor{black!6}\textbf{\ours{}}, online context & Online & $1.610\times$ & $0.1295$ & $7.572$\\
\bottomrule
\end{tabularx}
\end{table}
\paragraph{Datasets and backbones.}
We evaluated Qwen-Image-Edit~\citep{qwenimage} (Qwen) and the four-step distilled Qwen-Image-Lightning~\citep{qwenimagelightning} (Lightning) on GEdit-Bench \citep{step1xedit} with 606 examples, and FLUX.1 Kontext~\citep{fluxkontext} (FLUX) on the local-edit tasks of KontextBench.
For a fair comparison, all methods used the same image--instruction pairs.

\paragraph{Baselines.}
We chose baselines that cover spatial, temporal, and combined acceleration, namely token merging (ToMA~\citep{toma}), regional computation with reuse (SpotEdit, RegionE, RAS~\citep{spotedit,regione,ras}), token-wise caching (ToCa~\citep{toca}), and temporal caches that reuse (TeaCache~\citep{teacache}) or forecast (TaylorSeer and FoCa~\citep{taylorseer,foca}) features.
We also combined each temporal cache with \ours{}.

\paragraph{Evaluation metrics.}
LPIPS \citep{lpips} measures agreement with dense outputs.
VIEScore~\citep{viescore} jointly evaluates semantic consistency and perceptual quality.
We used GPT-4o as the evaluator for Tables~\ref{tab:efficiency_overview} and~\ref{tab:current_components}, and GPT-4.1 mini elsewhere in the main text (Appendix~\ref{app:baseline_judge}).

\paragraph{Implementation and efficiency.}
Following RegionE~\citep{regione}, both Qwen and FLUX used 28 denoising steps at full depth, with classifier-free guidance 4 for Qwen and distilled guidance 2.5 for FLUX.
Both editors ran on H100 GPUs with bfloat16 and batch size one.
Since source--dense image differences mix edits with reconstruction changes, we grouped edits by the update ratio $|U|/N$ into local ($<1/3$), intermediate ($1/3$ to $2/3$), and extensive ($>2/3$) groups, which hold 215, 98, and 293 Qwen edits and 292, 63, and 61 FLUX edits.
Speedup is the ratio of the mean latency of dense inference to that of each method, where latency includes selection, denoising, and decoding.
TFLOPs include selection and cache recomputation (Appendix~\ref{app:baseline_judge}).

\subsection{Sparse Execution and Edit Locality}
\label{sec:results}
\label{sec:benchmark_results}
\begin{figure*}[t]
\centering
\begin{subfigure}[t]{.492\textwidth}
\vspace{0pt}
\centering
\caption{Qwen-Image-Edit}
\label{fig:qualitative_current}
\includegraphics[width=\linewidth]{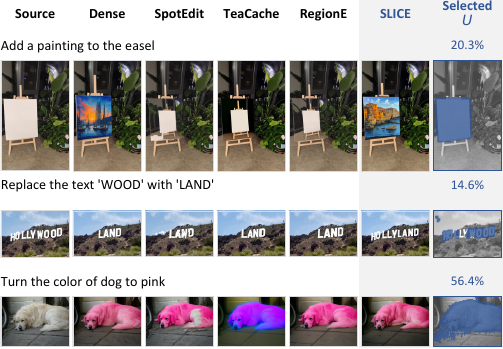}
\end{subfigure}\hfill
\begin{subfigure}[t]{.492\textwidth}
\vspace{0pt}
\centering
\caption{FLUX.1 Kontext}
\label{fig:qualitative_flux}
\includegraphics[width=\linewidth]{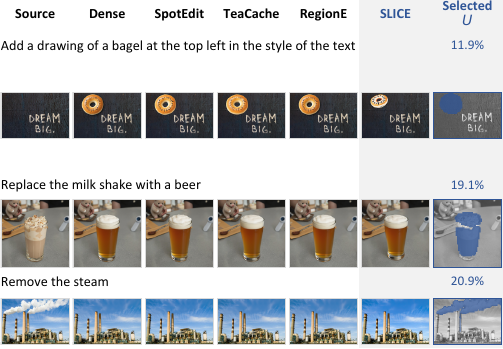}
\end{subfigure}
\caption{\textbf{Qualitative comparisons.}
The rightmost column overlays update tokens $U$ in blue on each source image and reports $|U|/N$.}
\label{fig:qualitative_models}
\end{figure*}

Table~\ref{tab:efficiency_overview} reports quality, speed, and computation on all edits (a) and for each update-ratio group (b).
Standalone \ours{} gives $1.61\times$ and $1.98\times$ speedups on Qwen and FLUX with VIEScore comparable to dense inference.
\ours{} is also faster than token merging (ToMA), the only purely spatial baseline, on both editors, with higher VIEScore and lower LPIPS.
The LPIPS of \ours{} to the dense output is about $0.13$ on both editors, which is higher than that of most baselines.
We conjecture that this deviation has two sources.
Outside $U$, positions follow the corrected source trajectory between dense evaluations.
Inside $U$, the editor attends to only a subset of the image tokens and generates a plausible edit that differs slightly from the dense output.

From extensive to local edits, the speedup of \ours{} increases by $71\%$ on Qwen and $84\%$ on FLUX, and reaches $2.24\times$ and $2.35\times$ on local edits.
In contrast, ToMA gives almost the same speedup in all groups.
This indicates that \ours{} turns the locality of an edit into savings, which dense inference and edit-agnostic token reduction do not exploit.

\subsection{Velocity Correction and Source Context}
\label{sec:calibration_results}

Table~\ref{tab:current_components} compares execution configurations of \ours{} on Qwen (Table~\ref{tab:flux_components} in the supplement for FLUX).

\paragraph{Velocity correction.}
Sparse execution without dense evaluations has the lowest VIEScore in Table~\ref{tab:current_components} and shows ghosting (Figure~\ref{fig:correction_qualitative}).
With the same full source context, adding dense evaluations at fixed steps 7 and 19 with velocity correction raises VIEScore from $7.036$ to $7.451$ and lowers LPIPS to the dense output, at a small cost in speed.
This indicates that the dense evaluations correct the drift of sparse predictions and are necessary to keep the editing quality.

\paragraph{Reducing the source context.}
With the same fixed steps, reducing the source context on a predetermined schedule (staged context) raises the speedup by $29\%$ over full context with similar VIEScore, although LPIPS to the dense output increases.
This indicates that the source-image tokens account for a large part of the cost of sparse execution, which corresponds to the limitation of regional prediction discussed in Section~\ref{sec:intro}.

\paragraph{Deciding the amount online.}
With the same online timing, online context selection is slightly faster than a fixed half context at comparable VIEScore and LPIPS.
Online selection reduces source tokens for $46.6\%$ of Qwen edits, retaining $69.2\%$ of their initial source-token count on average, and keeps the half context for the other edits.
This indicates that the amount of source context that can be removed without degrading the edit differs across edits.

\subsection{Temporal Caching and Distilled Editing}
\label{sec:cache_composition}
\paragraph{Complementarity.}
Combining \ours{} with TeaCache, TaylorSeer, or FoCa raises the speedup factors in Table~\ref{tab:efficiency_overview}(a) by 15.4--17.6\% on Qwen and 36.3--42.5\% on FLUX over the caches alone.
This indicates that the spatial savings of \ours{} add to the temporal savings of these caches.

\paragraph{Comparison with combined methods.}
The combinations are faster than all methods that combine spatial and temporal acceleration (RAS, SpotEdit, RegionE, and ToCa) on both editors.
On local edits, the VIEScore of the combinations is comparable to that of these methods on Qwen and lower on FLUX.
From extensive to local edits, the speedups of the combinations increase by 27--48\%, whereas those of the regional prediction methods, SpotEdit and RegionE, increase by only 2--15\%.
We attribute this difference to the full-length key/value sequence of regional prediction (Section~\ref{sec:intro}).

\paragraph{Speed--quality frontier.}
\label{sec:local_frontier}
Over the settings of each cache (Figure~\ref{fig:local_frontier}), the combinations lie on or above the curves of the caches alone, except that TeaCache alone is better at lower speeds on FLUX.

\paragraph{Distilled editing.}
Since four steps leave no room for later dense evaluations, \ours{} runs on Lightning without velocity correction.
Even in this setting, \ours{} adds $1.66\times$ local-edit speedup with comparable quality and is faster than both temporal caches on local edits (Appendix~\ref{app:current_benchmark_diagnostics}).
\ours{} also applies to video-to-video editing (Appendix~\ref{app:video}).

\subsection{Qualitative Comparisons}

Figure~\ref{fig:qualitative_models} pairs localized edits with the selected update tokens $U$.
On Qwen, \ours{} fills the blank canvas while preserving the scene, whereas several baselines leave it unchanged.
Appendices~\ref{app:current_benchmark_diagnostics} and~\ref{app:qualitative_current} show Lightning edits, additional comparisons, and failures.

\section{Conclusion}
\label{sec:conclusion}
\ours{} accelerates image editing by running the editor only on update and context tokens selected from a single edit evaluation.
Occasional dense evaluations correct sparse velocities and decide when to refresh the correction and how much source context to keep.
\ours{} achieves $2.24\times$ and $2.35\times$ local-edit speedups on Qwen and FLUX with competitive quality.
\ours{} is also compatible with temporal caching and four-step distilled editing without retraining.

\paragraph{Limitations.}
\label{sec:limitations}
The gains of \ours{} depend on how local an edit is.
In particular, when the editor changes regions beyond the instructed edit, \ours{} selects most tokens and gains little (Figure~\ref{fig:selection_failures}(a)).
Since the update tokens are fixed at step 0, \ours{} also cannot recover regions that this selection misses.
In addition, \ours{} has higher LPIPS to the dense output than most baselines, and some edits fail within $U$, such as incomplete text removal (Figure~\ref{fig:selection_failures}(b)).

\FloatBarrier
\clearpage
\endgroup

\section*{LLM Usage Statement}
The authors used Claude Code (Anthropic) and Codex (OpenAI) as assistants under their direction.
The assistants refined the wording and grammar of the authors' text and helped implement and run experiment and analysis code.
The authors directed all research and writing and take full responsibility for the content.

{
\small
\bibliographystyle{ieeenat_fullname}
\bibliography{main}
}

\clearpage
\maketitlesupplementary
\raggedbottom
\setcounter{table}{0}
\setcounter{figure}{0}
\renewcommand{\thetable}{S\arabic{table}}
\renewcommand{\thefigure}{S\arabic{figure}}
\renewcommand{\thealgorithm}{S\arabic{algorithm}}
\renewcommand{\theHtable}{supp.\arabic{table}}
\renewcommand{\theHfigure}{supp.\arabic{figure}}
\captionsetup{hypcap=false}
\appendix
\setcounter{dbltopnumber}{3}
\setcounter{topnumber}{1}
\renewcommand{\topfraction}{0.9}\renewcommand{\textfraction}{0.07}\renewcommand{\floatpagefraction}{0.75}
\renewcommand{\dbltopfraction}{0.9}\renewcommand{\dblfloatpagefraction}{0.75}
\startcontents[supp]\printcontents[supp]{}{1}[2]{\section*{Contents}}

\section{Implementation Details}
\label{app:online_method}
\subsection{Inference Procedure}
\label{app:observer_initialization}
Algorithm~\ref{alg:slice} summarizes inference with \ours{} for both editors.

\begin{algorithm}[!htb]
\caption{\textbf{Inference with \ours{}.}}
\label{alg:slice}
\small
\begin{algorithmic}[1]
\Require initial latent $z_0$, source latent $z_{\mathrm{src}}$, noise levels $\sigma_0,\dots,\sigma_{28}$, thresholds $\tau$ and $\theta$
\State \label{alg:slice:select}Evaluate $F_0(z_0)$ and select $U$, $\Cgen$, and $\Csrc$ from $D$ \Comment{Eq.~\ref{eq:selection_score}}
\State \label{alg:slice:step0}$z_1\gets z_0+h_0F_0(z_0)$ and initialize $e$ \Comment{Eq.~\ref{eq:observer_step0_reuse}}
\State \label{alg:slice:init}$q\gets\qinit$, $a\gets0$, $m\gets0$
\For{$t=1,\dots,27$}
  \State \label{alg:slice:sparse}Evaluate $B_t^{q}(z_t)$ and form $b_t^{q}$ \Comment{Eq.~\ref{eq:observer_base_velocity}}
  \State \label{alg:slice:stale}$E\gets r_0$ if $t=1$, else $E\gets E+\widehat\ell_t$ \Comment{Eq.~\ref{eq:staleness_summary}}
  \If{$E\geq\tau$, $t-a\geq2$, $m<6$, and $t\leq26$}\label{alg:slice:due}
    \State Evaluate $F_t(z_t)$ and measure $r_t$ \Comment{Eq.~\ref{eq:measured_compact_error}}
    \State \label{alg:slice:refresh}$e\gets F_t(z_t)-b_t^{q}$, $\widehat v_t\gets F_t(z_t)$, $a\gets t$, $E\gets0$
    \If{$m=0$}\label{alg:slice:first}
      \State \label{alg:slice:switch}$q\gets q^*$ \Comment{Eq.~\ref{eq:context_admissibility}}
    \EndIf
    \State $m\gets m+1$
  \Else
    \State \label{alg:slice:corrected}$\widehat v_t\gets b_t^{q}+e$ \Comment{Eq.~\ref{eq:observer_full_state_update}}
  \EndIf
  \State $z_{t+1}\gets z_t+h_t\widehat v_t$
\EndFor
\State \label{alg:slice:decode}Decode $z_{28}$
\end{algorithmic}
\end{algorithm}

Step 0 uses the initial dense edit velocity for the solver update and initializes the velocity correction outside $U$,
\begin{equation}
 \begin{aligned}
 z_1&=z_0+h_0F_0(z_0),\\
 e_{0,i}&=\begin{cases}
 0,&i\in U,\\
 F_{0,i}(z_0)-v^{\mathrm{src}}_{0,i},&i\notin U.
 \end{cases}
 \end{aligned}
 \label{eq:observer_step0_reuse}
\end{equation}
There is no sparse evaluation at step 0.

Let $m$ be the realized number of controller-triggered dense evaluations, distinct from the calibration target $K$.
With 28 solver updates, both models use 27 sparse evaluations and $1+m$ dense evaluations before temporal caching.
Each Qwen evaluation contains its usual two guidance branches, while each FLUX evaluation contains one forward pass.

\paragraph{Execution order.}
\label{app:context_switch}
Algorithm~\ref{alg:slice} proceeds as follows.
\begin{enumerate}
 \setlength{\itemsep}{1pt}
 \setlength{\parsep}{0pt}
 \item Evaluate the step-0 edit velocity, construct $U$, $\Cgen$, and $\Csrc$, and set $q=\qinit$~(lines~\ref{alg:slice:select} and~\ref{alg:slice:init}).
 \item Use the dense step-0 update and initialize the velocity correction as in Eq.~\ref{eq:observer_step0_reuse}~(line~\ref{alg:slice:step0}).
 \item At each sparse step, compute $B_t^{q_t}$, assemble the full-latent base, and update the staleness accumulator using that velocity~(lines~\ref{alg:slice:sparse} and~\ref{alg:slice:stale}).
 Before the first dense refresh, $\widehat\ell_t$ uses $r_0$, $B_1^{\qinit}$, and $\sigma_1$ in place of $r_a$, $B_a^{q_a}$, and $\sigma_a$ (Appendix~\ref{app:timing_model}).
 \item If a dense evaluation is due, evaluate $F_t(z_t)$ at the same state, store $e_t^{q_t}$ and the timing references, reset the accumulator, and use the dense solver update~(lines~\ref{alg:slice:due} to~\ref{alg:slice:refresh}).
 \item At the first controller-triggered dense evaluation only, select a new context level from the measured pre-switch error~(lines~\ref{alg:slice:first} and~\ref{alg:slice:switch}). Apply it at the next sparse step, retaining the just-measured correction and references.
 The velocity correction and velocity-change reference keep their pre-switch context until the next dense evaluation, leaving a temporary mismatch.
 \item At other steps, use Eq.~\ref{eq:observer_full_state_update}~(line~\ref{alg:slice:corrected}). Decode once after all solver updates~(line~\ref{alg:slice:decode}).
\end{enumerate}
Cache combinations modify step 3 (line~\ref{alg:slice:sparse}) as described in Section~\ref{sec:calibration}.

\subsection{Single-Pass Token Selection}
\label{app:single_pass_details}
\paragraph{Reconstruction drift and two-pass evidence.}
\label{app:two_pass_diagnostic}
Even a preservation prompt, e.g., ``preserve the input image exactly'', can produce reconstruction changes.
To separate such changes from the requested edit, a two-pass construction uses this no-edit prediction as a reference.
Let $V^{\mathrm{edit}}$, $V^{\mathrm{src}}$, and $V^{\mathrm{ref}}$ denote the initial edit, analytic-source, and no-edit velocities in the selection space.
At the same initial latent, the source-relative response decomposes as
\begin{equation}
 \begin{aligned}
 \delta&=V^{\mathrm{edit}}-V^{\mathrm{src}}\\
 &=\bigl(V^{\mathrm{edit}}-V^{\mathrm{ref}}\bigr)+R,\\
 R&=V^{\mathrm{ref}}-V^{\mathrm{src}}.
 \end{aligned}
 \label{eq:qwen_single_pass_evidence}
\end{equation}
The residual $R$ captures the no-edit reconstruction response, which can extend beyond the requested edit region.
After subtracting the reference prediction, we set $p_i=V_i^{\mathrm{edit}}-V_i^{\mathrm{ref}}$ and attenuate its component aligned with $R_i$.
\begin{equation}
 \begin{aligned}
 r_i^{\mathrm{two}}&=p_i-\lambda_{\mathrm{proj}}
 \frac{\langle p_i,R_i\rangle}{\max(\|R_i\|_2^2,\varepsilon_{\mathrm{proj}})}R_i,\\
 E_i^{\mathrm{two}}&=\|r_i^{\mathrm{two}}\|_2.
 \end{aligned}
 \label{eq:two_pass_drift_diagnostic}
\end{equation}
Here $\lambda_{\mathrm{proj}}$ controls attenuation and $\varepsilon_{\mathrm{proj}}>0$ is a floor for numerical stability.
This two-pass evidence requires an additional reference evaluation, which doubles the cost of the selection.
Our single-pass method instead estimates $R$ from source latents and the initial edit velocity, then applies local coherence, as detailed in Appendix~\ref{app:no_edit_residual}.
Columns (a)--(e) of Figure~\ref{fig:velocity_delta_correction} show the source image, drift-projected two-pass evidence, raw single-pass magnitude, local coherence, and coherence-weighted magnitude.
The magnitude maps share a scale, while coherence ranges from zero to one.
The coherence maps omit residual regression to isolate the effect of coherence.

\paragraph{Guidance-compatible velocities.}
For FLUX, the model velocities use its standard guidance and $V^{\mathrm{src}}=v_0^{\mathrm{src}}$ from Eq.~\ref{eq:source_trajectory}.
For Qwen, we write
\begin{equation}
 \begin{aligned}
 u&=v_-+g(v_+-v_-),\\
 \mathcal G(v_+,v_-)_i&=u_i\frac{\|v_{+,i}\|_2}{\|u_i\|_2}.
 \end{aligned}
\end{equation}
The initial edit evaluation supplies $v_{\mathrm{edit}}$ and the negative branch $v_-$.
We use $V^{\mathrm{edit}}=\mathcal G(v_{\mathrm{edit}},v_-)$ and $V^{\mathrm{src}}=\mathcal G(v_0^{\mathrm{src}},v_-)$.
The offline no-edit target uses the same guidance convention and negative branch.
Single-pass selection keeps the usual guidance branches and requires no additional no-edit evaluation.

\subsection{No-Edit Residual Estimation}
\label{app:flux_drift_operator}
\label{app:no_edit_residual}
\paragraph{Learning the no-edit response.}
Offline no-edit evaluations supply residual targets $R$ for learning an affine predictor $R^{(0)}=XW+b$ from packed source latents $X$.
Ridge regression is fitted separately on each calibration image, and equal-image averages of the weights and offsets define one frozen predictor per model.
This learned predictor supplies an initial reconstruction-response estimate without a separate no-edit evaluation at inference.

\paragraph{Image-specific adaptation.}
The initial edit velocity helps adapt the estimate to the current image, but also contains the editing response that token selection should preserve.
To avoid removing this editing response, we refine the estimate using tokens with smaller residuals and reduce the refinement when the response is spatially broad.
A model-specific strength $\lambda\in[0,1]$ minimizes normalized residual prediction error averaged equally over calibration images, without using endpoint quality scores.
We subtract $\lambda\widehat R$ from the source-relative response and apply the coherence score in Eq.~\ref{eq:single_pass_field}.

\paragraph{Fixed refinement settings.}
We use two trimmed ridge updates, each fitting $\delta-R^{(0)}$ on the 70\% of tokens with the smallest current residual norms.
For the final fitted correction $H$, the estimate is $\widehat R=R^{(0)}+(1-\alpha)H$, where $\alpha$ is the fraction of tokens whose initial residual norm exceeds $0.3$ times its 99th percentile.
These refinement settings and ridge parameters are fixed across images and shared by both models.
Both updates reuse source latents and the initial edit velocity.

\paragraph{Coherence settings.}
\label{app:coherence_settings}
Let $m_i=\|\widetilde\delta_i\|_2$ and let $\mathcal B$ be a $3\times3$ box mean with replicated padding.
The norm of the mean vector is at most the mean of the vector norms by the triangle inequality.
Their ratio therefore measures local directional agreement, approaching one for aligned responses and decreasing when neighboring directions cancel.
The normalized coherence satisfies $c_i\in[0,1]$.
We use it to attenuate the magnitude score,
\begin{equation}
 c_i=\frac{\|\mathcal B(\widetilde\delta)_i\|_2}{\mathcal B(m)_i+\varepsilon_{\mathrm{num}}},
 \qquad D_i=m_i\max(c_i,\varepsilon_{\mathrm{num}})^{\kappa s}.
 \label{eq:single_pass_field}
\end{equation}
For a positive exponent, lower coherence gives stronger attenuation.
The exponent controls the strength of this weighting, rather than following from the triangle inequality.
The global coefficient $\kappa$ is fixed, whereas $s$ adapts the attenuation to each image's directional inconsistency.
The numerical floor $\varepsilon_{\mathrm{num}}>0$ is separate from the initial noise $\epsilon$.
We set the image-level directional inconsistency to $s=|S|^{-1}\sum_{i\in S}(1-c_i)$ for $S=\{i:m_i>0.3\,Q_{0.99}(m)\}$, where $Q_{0.99}$ is the 99th percentile.

\subsection{Initial Token Selection}
\label{app:initial_support}
The rules of this subsection and their constants are the same for both editors, except for $\beta$, $u_0$ and the fitted $\lambda$ (Appendix~\ref{app:online_reporting}).
\paragraph{Update tokens.}
The initial mask contains tokens at or above a triangle threshold of the 256-bin histogram of $D$.
This threshold is the bin farthest from the line joining the histogram peak to the end of its longer tail.
Two $3\times3$ max-pooling dilations add neighboring grid cells around this seed.
Image-level concentration statistics adjust the requested area, and positive evidence outside the region determines whether additional high-scoring tokens enter $U$.
Since this update-set expansion can add nonadjacent tokens, it is distinct from the boundary growth used for context.
A peak core then removes weak parts of this set.
Tokens whose score $D_i$ is at least $\beta$ times the maximum of the $3\times3$ box mean of $D$ form connected pieces, and pieces smaller than $5\%$ of the largest piece are dropped.
The final $U$ keeps the selected tokens within one grid cell of the remaining pieces, with enclosed holes filled inside the selection.
To keep near-global edits whole, an extent fade scales $\beta$ by $\min\{1,(1-a)/(1-u_0)\}$, where $a$ is the fraction of tokens selected before the core.
The core therefore removes fewer tokens as $a$ approaches one and none at $a=1$.
Tokens removed by the core are treated like other tokens outside $U$.

\paragraph{Generated context.}
For context growth, we normalize the nonnegative field and combine it with a smoothed copy to rank candidates on the current one-cell boundary.
We add the highest-ranked candidates in batches until the requested token count is reached or no eligible positive scores remain.
If the boundary has no positive candidates, the search extends to other eligible positive-score positions.
Generated context consists of the resulting input set outside $U$, restricted to tokens within four grid cells of the final $U$.
All selected generated tokens traverse the full transformer depth, and both $U$ and $\Cgen$ remain fixed during denoising.

\paragraph{Source context.}
Source selection starts from an update-centered neighborhood, applies evidence-based count limits, and grows source context using the same field on the aligned grid.
The peak core leaves this source context unchanged.
Online context selection subsequently chooses a subset of $\Csrc$ at the first later dense evaluation.

\Needspace{8\baselineskip}
\section{Error and Context Sensitivity}
\label{app:timing_context_diagnostics}

\subsection{Early Dense Evaluations}
\label{app:diagnostic_protocols}
\begin{figure}[t]
  \centering
  \includegraphics[width=\linewidth]{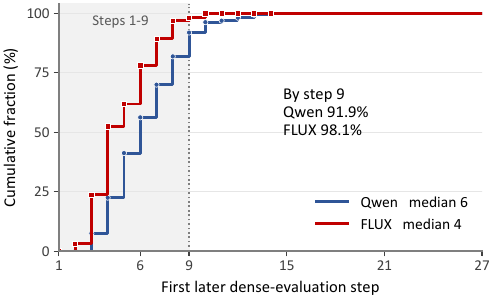}
  \caption{\textbf{First online dense-evaluation times.}
Cumulative fractions among completed calibration trajectories, excluding initialization at step 0.}
  \label{fig:first_dense_timing}
\end{figure}

Figure~\ref{fig:first_dense_timing} reports controller-triggered dense evaluations after step 0 in the calibration trajectories.
Both models start with half source context and use the thresholds $\tau$ of Table~\ref{tab:online_constants}.
The first later evaluation has median step 6 for Qwen and step 4 for FLUX.
By step 9, this evaluation has occurred in 147 of 160 completed Qwen trajectories (91.9\%) and 157 of 160 completed FLUX trajectories (98.1\%).
All 160 trajectories of each model complete, and every one has a later dense evaluation.

\begin{figure}[t]
  \centering
  \includegraphics[width=\linewidth]{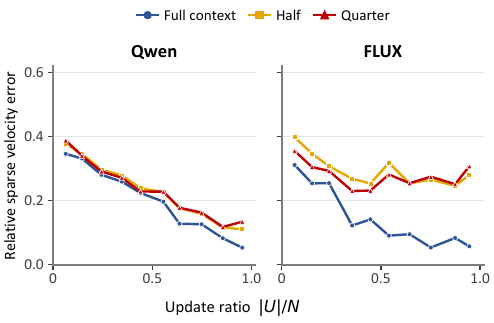}
  \caption{\textbf{Sparse velocity error over steps 1--9.}
Full retains the initially selected source set.
Quarter also keeps the source tokens around $U$.}
  \label{fig:motivation_error}
\end{figure}

Figure~\ref{fig:motivation_error} summarizes each image's relative velocity error over steps 1--9, the earliest common window covering over 90\% of the observed first evaluations.
The recordings use 28 solver updates indexed 0--27, with dense initialization at step 0 and same-state evaluations at steps 1--9.
The reference trajectories are the trajectories of \ours{}.
We compare dense and sparse velocities at the same latent without changing the reference trajectory.
The figure includes all 160 cases of each model.
At each recorded state, the error is $\|e_t^q\|_U/\|F_t(z_t)\|_U$, with the same update set across source-context comparisons.

Lines show means within all nonempty update-ratio intervals of width $0.1$.
Quarter context also keeps the source tokens around $U$, and half context does not.
Reaveraging over steps 1--3 or 1--6 keeps the ordering of mean relative errors over all included cases, which is full $<$ half $<$ quarter for Qwen and full $<$ quarter $<$ half for FLUX.
This check concerns the overall case mean, rather than monotonicity for every image or ratio bin.

\subsection{Dense-Evaluation Value Across Denoising Steps}
\label{app:observation_value}
\begin{figure}[!htbp]
  \centering
  \includegraphics[width=\linewidth]{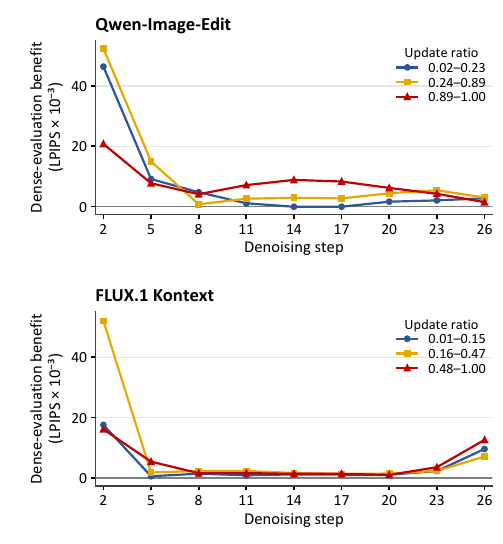}
  \caption{\textbf{Dense-evaluation benefit across denoising steps.}
Higher values indicate a larger reduction in final regional LPIPS from an additional dense evaluation.
Colors group images by update-ratio thirds.}
  \label{fig:correction_value}
\end{figure}

The dense evaluation diagnostic adds one dense evaluation to a reference trajectory and measures the reduction in final \emph{regional LPIPS}, the LPIPS to the dense output within the dilated update region.
The reference trajectory is \ours{} with half source context, with dense evaluations fixed at the times the online controller chose.
The added dense evaluation is placed at every third step from step 2 to step 26.
Figure~\ref{fig:correction_value} groups images by equal-count thirds of the update ratio.
The benefit varies across denoising steps.

\subsection{Timing of Context Sensitivity}
\label{app:context_once_evidence}
\begin{figure}[!htbp]
  \centering
  \includegraphics[width=\linewidth]{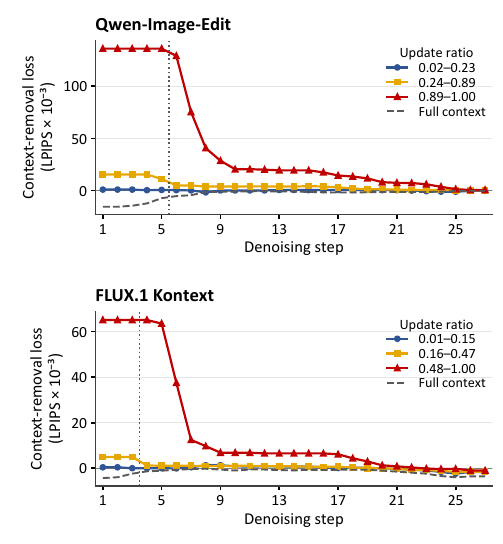}
  \caption{\textbf{Source-context sensitivity across denoising steps.}
Curves show changes in final regional LPIPS from modifying context within one interval.}
  \label{fig:context_need}
\end{figure}

The context-branching diagnostic changes source context in one trajectory segment while keeping all other segments and dense evaluation times fixed.
The diagnostic covers 601 Qwen segments and 685 FLUX segments from 160 images each, with the reference trajectory of Appendix~\ref{app:observation_value} as the base for each image.
The endpoint metric is LPIPS to dense over the dilated update region.
Replacing half context with one-sixteenth context changes this metric by $+0.0620$, $+0.0040$, and $+0.0042$ on average in Qwen's first, middle, and last segments.
The corresponding FLUX values are $+0.0450$, $+0.0046$, and $-0.0025$.
These means summarize correlated trajectory segments within each image.
Figure~\ref{fig:context_need} reports group medians within update-ratio thirds when reducing context from one half to one sixteenth.
The dashed curve increases half to full context across all images, and the dotted line marks the median first later dense evaluation of \ours{}.
Each interval's endpoint effect is repeated over the steps it covers.
Intervals start at step 1 or a later dense evaluation.
They end before the next dense evaluation or when denoising ends.

The largest average effect is early.
In the last segment, the median change is below $0.002$ in magnitude in every third of both models.

\section{Calibration and Online Decisions}
\label{app:online_calibration}
Predictors are fitted on 160 image--instruction pairs from AnyEdit \citep{anyedit}, Emu Edit \citep{emuedit}, and OmniEdit \citep{omniedit}, which are disjoint from the benchmarks.
Leaving out one calibration dataset at a time gives $R^2=0.892$--$0.911$ for the timing predictor of Qwen and $0.933$--$0.937$ for that of FLUX, for log staleness on fixed-context diagnostic traces.

\subsection{Timing of Dense Evaluations}
\label{app:timing_model}
\paragraph{From residual reuse to correction staleness.}
EasyCache reuses the difference between a model output and its input, estimating when this difference needs refreshing~\citep{easycache}.
\ours{} instead retains the difference between dense and sparse velocities, while recomputing sparse transformer features.
For fixed source context $q$, define $e_t^q=F_t(z_t)-b_t^q$.
Subtracting the corrected velocity from the dense velocity gives
\begin{equation}
 \begin{aligned}
 F_t[U]-(B_t^q+e_a^q[U])&=e_t^q[U]-e_a^q[U],\\
 \ell_{t,a}&=\frac{\|e_t^q[U]-e_a^q[U]\|_2}{\|F_t[U]\|_2}.
 \end{aligned}
 \label{eq:correction_staleness_identity}
\end{equation}
Thus, the target is the error caused by retaining an earlier correction at the current state.
The normalization makes this error relative to the current dense velocity.

\paragraph{A multiplicative approximation.}
TeaCache calibrates an inexpensive change indicator against output changes, and EasyCache uses a measured input--output change ratio~\citep{teacache,easycache}.
These motivate estimating an unavailable change from quantities already computed during inference.
Our inputs describe the measured discrepancy $r_a$, subsequent sparse-velocity change $d_t$, retained token count $n_t=\ngen+|\Csrc(q_t)|$, and elapsed noise-level distance $\Delta\sigma_{t,a}=\sigma_a-\sigma_t$.
We approximate their effects as separable scale factors.
Specifically, multiplying one positive input by $c$ is assumed to multiply predicted staleness by $c^{\alpha_j}$, with the other inputs fixed.
Applying this assumption to each input gives
\begin{equation}
 \widehat\ell_t=\exp(\alpha_0)\,r_a^{\alpha_r}d_t^{\alpha_d}
 n_t^{\alpha_n}(\Delta\sigma_{t,a})^{\alpha_\sigma}.
 \label{eq:staleness_power_model}
\end{equation}
Token count accounts for how much image information the sparse evaluation retains, and noise-level distance distinguishes equal velocity changes reached over different denoising intervals.
Both are conditioning variables in the fitted model, rather than additional error terms with separately established bounds.
Taking logarithms gives the fitted model,
\begin{equation}
 \begin{aligned}
 \log\widehat\ell_t={}&\alpha_0+\alpha_r\log r_a+\alpha_d\log d_t\\
 &+\alpha_n\log n_t+\alpha_\sigma\log\Delta\sigma_{t,a}.
 \end{aligned}
 \label{eq:staleness_predictor}
\end{equation}
The coefficients describe proportional sensitivities, and fitting log staleness penalizes multiplicative prediction errors.
This scaling assumption specifies our surrogate, rather than being implied by Eq.~\ref{eq:correction_staleness_identity} or established by the caching references.
It does not make the four observed scalars sufficient to determine the true residual change.

\paragraph{Calibration and refresh.}
Table~\ref{tab:online_constants} specifies Eq.~\ref{eq:staleness_predictor}.
Qwen uses the displayed coefficients. FLUX coefficients and thresholds are rounded for display.
The thresholds give means of $K=2.82$ (Qwen) and $K=3.32$ (FLUX) later dense evaluations on the calibration images.
Realized counts can change with source context.
Before the first later dense evaluation, the controller uses the token-count prior $r_0=\exp(a_0)n^{b_0}$ in place of $r_a$.
The fitted priors are $(a_0,b_0)=(4.8117,-0.7938)$ for Qwen's half context and $(4.1293,-0.6264)$ for FLUX's half context.
The first sparse step initializes $E=r_0$ and the velocity-change reference.
Subsequent steps add their predicted staleness, so $E$ is the sum of the predicted velocity errors of the sparse steps since the latest dense evaluation.
This sum is a refresh indicator, not a bound on final-image error, and omits the step size $h_t$ because $\tau$ is calibrated for the sum itself.
A dense evaluation resets $E$ and refreshes the measured error, sparse velocity reference, and noise level at the dense step.
Dense evaluations are at least two updates apart, with at most six later dense evaluations and none after step 26.
The predictor parameters remain fixed after a context switch.

\begin{table}[t]
\centering
\caption{\textbf{Correction-staleness coefficients and dense-evaluation thresholds.}}
\label{tab:online_constants}
\footnotesize
\setlength{\tabcolsep}{3pt}
\begin{tabular}{@{}lrrrrrr@{}}
\toprule
Model & $\alpha_0$ & $\alpha_r$ & $\alpha_d$ & $\alpha_n$ & $\alpha_\sigma$ & $\tau$\\
\midrule
Qwen & $1.125$ & $0.506$ & $0.520$ & $-0.126$ & $0.042$ & $1.2972$\\
FLUX & $1.3711$ & $0.5915$ & $0.7016$ & $-0.1254$ & $0.0572$ & $1.33$\\
\bottomrule
\end{tabular}
\end{table}

\subsection{Source-Context Masks and Sensitivity}
\label{app:context_masks}
We subsample the initially selected source context $\Csrc$ on fixed spatial grids, analogous to the token partitioning explored in ToMeSD~\citep{tomesd}.
At $q=1/2$, we use a checkerboard pattern, while $q=1/4$ and $q=1/16$ use regular grids with strides of two and four tokens, respectively.
At $q<1/2$, both models additionally retain source tokens within two grid cells on either side of the boundary of $U$.
This boundary band is the difference between dilation and erosion of $U$.
Full context uses $\Csrc(1)=\Csrc$.
The pattern is never resampled.
The level $q$ is not the actual retained token fraction, and masks at different levels need not be nested.

For each candidate $q$, calibration measures the relative sparse error $r_a^q$ at the same latent state and its increase over full context,
\begin{equation}
 s_q^{\mathrm{ctx}}=(r_a^q-r_a^1)/r_a^1.
 \label{eq:context_sensitivity}
\end{equation}
The sensitivity predictor is
\begin{equation}
 \widetilde s_q=\exp\bigl(\beta_{q,0}+\beta_{q,1}\log r_a
             +\beta_{q,2}\log\ngen+\beta_{q,3}\sigma_a\bigr).
 \label{eq:context_predictor_details}
\end{equation}
The measured error $r_a$ characterizes the current sparse approximation, $\ngen$ describes the available generated-image context, and $\sigma_a$ distinguishes denoising stages with different context needs (Figure~\ref{fig:context_need}).
Separate fits account for the different source masks at each candidate level.
The target is the relative increase in same-state approximation error of sparse execution over full context, as defined in Eq.~\ref{eq:context_sensitivity}.
Nonpositive target increases are floored at $10^{-3}$ before fitting in log space, and $r_a$ is floored at $10^{-6}$ at inference.
A cumulative maximum in the order $1/2,1/4,1/16$ makes predicted sensitivity nondecreasing as the selection level decreases.
Since a lower level does not always retain fewer tokens, we check actual token counts when forming the eligible set,
\begin{equation}
 \mathcal Q_a=\left\{\begin{aligned}
 q\in\{1/16,1/4,1/2\}:\;&q<\qinit,\\
 &|\Csrc(q)|<|\Csrc(\qinit)|,\\
 &\widehat s_q^{\mathrm{ctx}}\leq\theta
 \end{aligned}\right\}.
 \label{eq:context_admissibility}
\end{equation}
The chosen level is $q^*=\min\mathcal Q_a$, or $\qinit$ if no candidate qualifies.
Table~\ref{tab:context_coefficients} gives rounded coefficients for each model's initial context.
The input is the error under $\qinit$, although the target remains relative to full context.

\begin{table}[!t]
\centering
\caption{\textbf{Source-context sensitivity coefficients.}}
\label{tab:context_coefficients}
\small
\setlength{\tabcolsep}{3.5pt}
\begin{tabular}{@{}lrrrr@{}}
\toprule
$q$ & $\beta_0$ & $\beta_1$ & $\beta_2$ & $\beta_3$\\
\midrule
\multicolumn{5}{@{}l}{\textbf{Qwen}}\\
$1/2$ & $-15.4362$ & $-1.1892$ & $1.2435$ & $2.0649$\\
$1/4$ & $-11.4047$ & $-1.7283$ & $0.7167$ & $1.8432$\\
$1/16$ & $-8.3411$ & $-1.7053$ & $0.2981$ & $3.0523$\\
\midrule
\multicolumn{5}{@{}l}{\textbf{FLUX}}\\
$1/2$ & $-4.6710$ & $0.9446$ & $1.9817$ & $-10.8211$\\
$1/4$ & $-18.2961$ & $0.6208$ & $3.3113$ & $-8.1636$\\
$1/16$ & $-19.4347$ & $0.5342$ & $3.1798$ & $-5.5442$\\
\bottomrule
\end{tabular}
\end{table}

The fits use 320 first-dense measurements from 160 Qwen images and 160 from 160 FLUX images.

\subsection{Parameter Selection}
\label{app:online_reporting}
\paragraph{Fitted quantities.}
\label{app:calibration_cost}
The predictor coefficients are fitted on the calibration pairs, and the context count check itself has no fitted parameter.
Recording the dense-evaluation traces that fit the timing predictor of Appendix~\ref{app:timing_model} takes $5.07$ GPU-hours for Qwen and $1.91$ for FLUX on H100 GPUs.

\paragraph{Selected settings.}
Given a target mean number of later dense evaluations, a procedure on the 160 calibration pairs sets $\tau$ and $\beta$, with the fitted predictors held fixed.
$\tau$ is set so that the mean number of later dense evaluations on these pairs reaches the target.
$\beta$ is the largest value on a grid of $0.1$ whose peak core keeps at least $85\%$ of the dense edit energy in $U$.
This procedure, including the dense outputs and step-0 maps for $\beta$, takes about $3.8$ GPU-hours for Qwen and $2.0$ for FLUX.
$\theta$ is selected among calibration-derived thresholds by comparing speed and editing quality.
For the extent fade of the peak core, we compared candidate settings by VIEScore and speed on calibration pairs disjoint from the benchmarks and selected $u_0=0.7$ for Qwen and $u_0=0.8$ for FLUX.

\paragraph{Summary.}
The settings of the two editors are listed below.
\begin{center}
\footnotesize
\setlength{\tabcolsep}{5pt}
\renewcommand{\arraystretch}{1.08}
\begin{tabular}{@{}llrr@{}}
\toprule
 & & Qwen & FLUX\\
\midrule
\multicolumn{4}{@{}l}{\emph{Selected for each editor}}\\
Dense-evaluation threshold & $\tau$ & $1.2972$ & $1.33$\\
Source-context threshold & $\theta$ & $0.6307$ & $0.15$\\
Peak-core level & $\beta$ & $0.3$ & $0.4$\\
Extent fade & $u_0$ & $0.7$ & $0.8$\\
\midrule
\multicolumn{4}{@{}l}{\emph{Fitted on calibration images}}\\
No-edit strength & $\lambda$ & $0.52$ & $0.89$\\
\multicolumn{2}{@{}l}{Staleness coefficients} & \multicolumn{2}{r@{}}{Table~\ref{tab:online_constants}}\\
\multicolumn{2}{@{}l}{Context coefficients} & \multicolumn{2}{r@{}}{Table~\ref{tab:context_coefficients}}\\
\midrule
\multicolumn{4}{@{}l}{\emph{Shared by both editors}}\\
Coherence exponent & $\kappa$ & \multicolumn{2}{c}{$3$}\\
\multicolumn{2}{@{}l}{Token-selection rules} & \multicolumn{2}{r@{}}{Appendix~\ref{app:initial_support}}\\
\bottomrule
\end{tabular}
\end{center}
Only the first four values are selected for each editor, and the remaining quantities are fitted on the calibration images or shared by both editors.
Each setting is then kept fixed for all pairs.

\section{Evaluation Details}
\label{app:baseline_judge}
\subsection{Evaluation Protocol}
The comparison tables use the same update-ratio groups for all methods.
Shared model and hardware settings are specified in Section~\ref{sec:implementation_details}.
The quantitative Lightning comparison uses four updates without later dense evaluations.
Conditioning is prepared before timed inference.
LPIPS compares each output with its corresponding dense output and measures fidelity to that editor, not instruction-following quality.
We use the VIEScore prompts, preprocessing, and scoring rules~\citep{viescore}, with \texttt{gpt-4o-2024-08-06} as the evaluator for Tables~\ref{tab:efficiency_overview}, \ref{tab:current_components}, \ref{tab:gedit_task_categories}, \ref{tab:kontext_full}, \ref{tab:kontext_full_dist} and~\ref{tab:fixed_budget}, and \texttt{gpt-4.1-mini-2025-04-14} for the other results.
Semantic consistency and perceptual quality are each the minimum of their rubric scores, and the overall score is the geometric mean of the two.

\subsection{A Second Judge}
\label{app:second_judge}
Table~\ref{tab:efficiency_overview_mini} repeats Table~\ref{tab:efficiency_overview} with GPT-4.1 mini.
The ablations in this supplement use \texttt{gpt-4.1-mini-2025-04-14} as the evaluator, except Table~\ref{tab:fixed_budget}. Since these ablations build on the configurations of Table~\ref{tab:efficiency_overview}, the table uses the same rows and images with this evaluator.

\begin{table*}[!t]
\centering
\caption{\textbf{Quality, speed and computation judged with gpt-4.1-mini-2025-04-14.} The rows and images of Table~\ref{tab:efficiency_overview}, scored by a second judge.
(a) Aggregate results. (b) Results by update ratio.
VIE denotes VIEScore. Spatial denotes token selection or merging, and Temporal denotes reuse or prediction of intermediate transformer features across denoising steps, including cached attention keys and values.
\rowlegend{spatialrow}{Blue}, \rowlegend{temporalrow}{red}, and \rowlegend{combinedrow}{purple} rows indicate spatial, temporal, and combined acceleration. Speedup is relative to dense inference.}
\label{tab:efficiency_overview_mini}
\begin{subtable}[t]{.415\textwidth}
\centering
\caption{Aggregate results}
\label{tab:aggregate_efficiency_mini}
\label{tab:main_viescore_mini}
\fontsize{6.4}{8}\selectfont
\setlength{\tabcolsep}{1.4pt}
\renewcommand{\arraystretch}{1.12}
\begin{tabularx}{\linewidth}{@{}>{\raggedright\arraybackslash}X cc rrrr@{}}
\toprule
& \multicolumn{2}{c}{\textbf{Type}} & \multicolumn{4}{c}{All edits} \\
\cmidrule(lr){2-3}\cmidrule(lr){4-7}
\textbf{Method} & Spatial & Temporal & LPIPS$\downarrow$ & VIE$\uparrow$ & Speedup$\uparrow$ & TFLOPs$\downarrow$ \\
\midrule
\multicolumn{7}{l}{\textbf{Qwen-Image-Edit on GEdit-Bench}} \\
Dense~\citep{qwenimage} & \nocheck & \nocheck & 0.0000 & 7.286 & 1.00 & 10954.4 \\
\rowcolor{spatialrow}ToMA~\citep{toma} & \spatialcheck & \nocheck & 0.1727 & 6.936 & 1.10 & 9881.5 \\
\rowcolor{combinedrow}RAS~\citep{ras} & \spatialcheck & \temporalcheck & 0.0414 & 7.231 & 1.16 & 9111.7 \\
\rowcolor{combinedrow}SpotEdit~\citep{spotedit} & \spatialcheck & \temporalcheck & 0.1837 & 6.262 & 1.63 & 4853.4 \\
\rowcolor{combinedrow}RegionE~\citep{regione} & \spatialcheck & \temporalcheck & 0.0457 & 7.223 & 2.05 & 4692.4 \\
\rowcolor{combinedrow}ToCa~\citep{toca} & \spatialcheck & \temporalcheck & 0.0639 & 7.172 & 2.45 & 3661.1 \\
\rowcolor{temporalrow}FoCa~\citep{foca} & \nocheck & \temporalcheck & 0.1691 & 6.772 & 2.52 & 4311.8 \\
\rowcolor{temporalrow}TaylorSeer~\citep{taylorseer} & \nocheck & \temporalcheck & 0.0551 & 7.218 & 2.53 & 4311.8 \\
\rowcolor{temporalrow}TeaCache~\citep{teacache} & \nocheck & \temporalcheck & 0.1052 & 6.997 & 3.29 & 3139.6 \\
\midrule
\rowcolor{spatialrow}\textbf{\ours{}} & \spatialcheck & \nocheck  & 0.1295 & 7.208 & 1.61 & 6479.9 \\
\rowcolor{combinedrow}\textbf{\ours{} + FoCa} & \spatialcheck & \temporalcheck  & 0.1674 & 6.956 & 2.91 & 3557.2 \\
\rowcolor{combinedrow}\textbf{\ours{} + TaylorSeer} & \spatialcheck & \temporalcheck  & 0.1487 & 7.086 & 2.97 & 3482.5 \\
\rowcolor{combinedrow}\textbf{\ours{} + TeaCache} & \spatialcheck & \temporalcheck  & 0.1531 & 6.925 & 3.83 & 2722.7 \\
\midrule
\multicolumn{7}{l}{\textbf{FLUX.1 Kontext on KontextBench}} \\
Dense~\citep{fluxkontext} & \nocheck & \nocheck & 0.0000 & 5.447 & 1.00 & 4621.1 \\
\rowcolor{spatialrow}ToMA~\citep{toma} & \spatialcheck & \nocheck & 0.2266 & 5.540 & 1.12 & 3971.6 \\
\rowcolor{combinedrow}RAS~\citep{ras} & \spatialcheck & \temporalcheck & 0.0453 & 5.547 & 1.16 & 3769.4 \\
\rowcolor{combinedrow}SpotEdit~\citep{spotedit} & \spatialcheck & \temporalcheck & 0.0453 & 5.455 & 1.66 & 1791.0 \\
\rowcolor{temporalrow}TaylorSeer~\citep{taylorseer} & \nocheck & \temporalcheck & 0.0335 & 5.504 & 2.12 & 1822.2 \\
\rowcolor{temporalrow}FoCa~\citep{foca} & \nocheck & \temporalcheck & 0.0399 & 5.513 & 2.19 & 1822.2 \\
\rowcolor{combinedrow}RegionE~\citep{regione} & \spatialcheck & \temporalcheck & 0.0261 & 5.462 & 2.57 & 1652.0 \\
\rowcolor{combinedrow}ToCa~\citep{toca} & \spatialcheck & \temporalcheck & 0.0480 & 5.588 & 0.91 & 1712.6 \\
\rowcolor{temporalrow}TeaCache~\citep{teacache} & \nocheck & \temporalcheck & 0.0453 & 5.618 & 2.76 & 1650.7 \\
\midrule
\rowcolor{spatialrow}\textbf{\ours{}} & \spatialcheck & \nocheck  & 0.1259 & 5.489 & 1.98 & 2174.5 \\
\rowcolor{combinedrow}\textbf{\ours{} + FoCa} & \spatialcheck & \temporalcheck  & 0.1412 & 5.390 & 2.98 & 1309.6 \\
\rowcolor{combinedrow}\textbf{\ours{} + TaylorSeer} & \spatialcheck & \temporalcheck  & 0.1450 & 5.396 & 3.02 & 1259.7 \\
\rowcolor{combinedrow}\textbf{\ours{} + TeaCache} & \spatialcheck & \temporalcheck  & 0.1331 & 5.425 & 3.87 & 1085.6 \\
\bottomrule
\end{tabularx}
\end{subtable}
\hfill
\begin{subtable}[t]{.565\textwidth}
\centering
\caption{Results by update ratio}
\label{tab:main_efficiency_mini}
\fontsize{6.4}{8}\selectfont
\setlength{\tabcolsep}{1.1pt}
\renewcommand{\arraystretch}{1.12}
\begin{tabularx}{\linewidth}{@{}>{\raggedright\arraybackslash}X rrr @{\hspace{4pt}} rrr @{\hspace{4pt}} rrr@{}}
\toprule
& \multicolumn{3}{c}{Local} & \multicolumn{3}{c}{Intermediate} & \multicolumn{3}{c}{Extensive} \\
\cmidrule(lr){2-4}\cmidrule(lr){5-7}\cmidrule(l){8-10}
\textbf{Method} & VIE$\uparrow$ & Speedup$\uparrow$ & TFLOPs$\downarrow$ & VIE$\uparrow$ & Speedup$\uparrow$ & TFLOPs$\downarrow$ & VIE$\uparrow$ & Speedup$\uparrow$ & TFLOPs$\downarrow$ \\
\midrule
\multicolumn{10}{l}{\textbf{Qwen-Image-Edit on GEdit-Bench}} \\
Dense~\citep{qwenimage}  & 7.521 & $1.00$ & 10953.2 & 7.086 & $1.00$ & 10919.8 & 7.179 & $1.00$ & 10966.7 \\
\rowcolor{spatialrow}ToMA~\citep{toma}  & 7.032 & $1.10$ & 9880.4 & 6.814 & $1.10$ & 9851.3 & 6.905 & $1.10$ & 9892.3 \\
\rowcolor{combinedrow}RAS~\citep{ras}  & 7.339 & $1.16$ & 9110.5 & 7.043 & $1.16$ & 9082.8 & 7.215 & $1.17$ & 9122.1 \\
\rowcolor{combinedrow}SpotEdit~\citep{spotedit}  & 6.962 & $1.76$ & 4247.6 & 5.987 & $1.65$ & 4770.2 & 5.840 & $1.54$ & 5325.4 \\
\rowcolor{combinedrow}RegionE~\citep{regione}  & 7.361 & $2.17$ & 4336.2 & 7.202 & $2.07$ & 4617.0 & 7.128 & $1.96$ & 4978.6 \\
\rowcolor{combinedrow}ToCa~\citep{toca}  & 7.347 & $2.45$ & 3660.8 & 7.027 & $2.45$ & 3649.7 & 7.091 & $2.45$ & 3665.2 \\
\rowcolor{temporalrow}FoCa~\citep{foca}  & 6.984 & $2.52$ & 4311.3 & 6.904 & $2.52$ & 4298.2 & 6.572 & $2.52$ & 4316.6 \\
\rowcolor{temporalrow}TaylorSeer~\citep{taylorseer}  & 7.398 & $2.53$ & 4311.3 & 7.284 & $2.53$ & 4298.2 & 7.063 & $2.53$ & 4316.6 \\
\rowcolor{temporalrow}TeaCache~\citep{teacache}  & 7.083 & $3.29$ & 3139.2 & 6.969 & $3.29$ & 3129.7 & 6.944 & $3.29$ & 3143.1 \\
\midrule
\rowcolor{spatialrow}\textbf{\ours{}}  & 7.372 & $2.24$ & 4481.4 & 6.992 & $1.76$ & 5942.7 & 7.160 & $1.31$ & 8124.3 \\
\rowcolor{combinedrow}\textbf{\ours{} + FoCa}  & 7.197 & $3.44$ & 2932.3 & 6.639 & $3.08$ & 3379.5 & 6.885 & $2.57$ & 4074.6 \\
\rowcolor{combinedrow}\textbf{\ours{} + TaylorSeer}  & 7.283 & $3.57$ & 2825.0 & 6.794 & $3.14$ & 3310.6 & 7.038 & $2.61$ & 4021.8 \\
\rowcolor{combinedrow}\textbf{\ours{} + TeaCache}  & 7.280 & $4.37$ & 2339.2 & 6.630 & $4.12$ & 2517.1 & 6.763 & $3.44$ & 3072.2 \\
\midrule
\multicolumn{10}{l}{\textbf{FLUX.1 Kontext on KontextBench}} \\
Dense~\citep{fluxkontext}  & 5.820 & $1.00$ & 4619.4 & 4.853 & $1.00$ & 4624.5 & 4.273 & $1.00$ & 4625.7 \\
\rowcolor{spatialrow}ToMA~\citep{toma}  & 5.931 & $1.12$ & 3970.2 & 4.831 & $1.12$ & 3974.4 & 4.398 & $1.12$ & 3975.5 \\
\rowcolor{combinedrow}RAS~\citep{ras}  & 5.949 & $1.16$ & 3768.0 & 5.028 & $1.17$ & 3772.2 & 4.162 & $1.16$ & 3773.2 \\
\rowcolor{combinedrow}SpotEdit~\citep{spotedit}  & 5.824 & $1.73$ & 1672.2 & 5.032 & $1.54$ & 2071.6 & 4.128 & $1.50$ & 2069.9 \\
\rowcolor{temporalrow}TaylorSeer~\citep{taylorseer}  & 5.905 & $2.12$ & 1821.5 & 4.882 & $2.12$ & 1823.5 & 4.226 & $2.12$ & 1824.0 \\
\rowcolor{temporalrow}FoCa~\citep{foca}  & 5.860 & $2.19$ & 1821.5 & 5.053 & $2.19$ & 1823.5 & 4.329 & $2.19$ & 1824.0 \\
\rowcolor{combinedrow}RegionE~\citep{regione}  & 5.854 & $2.59$ & 1636.4 & 4.854 & $2.51$ & 1708.3 & 4.217 & $2.55$ & 1668.8 \\
\rowcolor{combinedrow}ToCa~\citep{toca}  & 5.996 & $0.91$ & 1712.0 & 5.148 & $0.91$ & 1713.8 & 4.091 & $0.92$ & 1714.3 \\
\rowcolor{temporalrow}TeaCache~\citep{teacache}  & 6.051 & $2.76$ & 1650.6 & 5.063 & $2.78$ & 1645.6 & 4.119 & $2.75$ & 1656.4 \\
\midrule
\rowcolor{spatialrow}\textbf{\ours{}}  & 5.857 & $2.35$ & 1788.9 & 4.790 & $1.63$ & 2688.4 & 4.453 & $1.28$ & 3489.5 \\
\rowcolor{combinedrow}\textbf{\ours{} + FoCa}  & 5.763 & $3.27$ & 1193.1 & 4.587 & $2.70$ & 1441.0 & 4.434 & $2.27$ & 1731.7 \\
\rowcolor{combinedrow}\textbf{\ours{} + TaylorSeer}  & 5.716 & $3.34$ & 1136.1 & 4.786 & $2.71$ & 1401.7 & 4.493 & $2.25$ & 1704.7 \\
\rowcolor{combinedrow}\textbf{\ours{} + TeaCache}  & 5.734 & $4.23$ & 982.4 & 4.814 & $3.48$ & 1223.1 & 4.576 & $3.01$ & 1437.6 \\
\bottomrule
\end{tabularx}
\end{subtable}
\end{table*}

\subsection{GEdit-Bench Results by Task Category}
\label{app:gedit_task_categories}
Table~\ref{tab:gedit_task_categories} breaks down the Qwen-Image-Edit VIEScore results of Table~\ref{tab:efficiency_overview} by GEdit-Bench task category.
It uses the same 606 image--instruction pairs and the same \texttt{gpt-4o-2024-08-06} evaluations.
Every category uses all judgments of each output.
The reported standard deviation is the sample standard deviation of the judgment-level category means, not variation across images.

\begin{table*}[!t]
\centering
\caption{\textbf{GEdit-Bench VIEScore by task category.} Qwen-Image-Edit on the evaluation population of Table~\ref{tab:efficiency_overview}. Scores are mean $\pm$ sample standard deviation over the judgments of each output, and higher is better. The final column is the difference of the displayed means, \ours{} minus Dense.}
\label{tab:gedit_task_categories}
\fontsize{8}{10}\selectfont
\setlength{\tabcolsep}{5pt}
\begin{tabular}{lrrrrrr}
\toprule
Task category & $n$ & Dense & RegionE & TaylorSeer & \ours{} & $\Delta$ vs. Dense \\
\midrule
Background change & 40 & $7.821 \pm 0.078$ & $7.797 \pm 0.092$ & $7.739 \pm 0.067$ & $7.656 \pm 0.083$ & $-0.165$ \\
Color alteration & 40 & $7.662 \pm 0.146$ & $7.683 \pm 0.181$ & $7.557 \pm 0.171$ & $7.426 \pm 0.203$ & $-0.236$ \\
Material alteration & 40 & $7.239 \pm 0.124$ & $7.454 \pm 0.059$ & $7.118 \pm 0.100$ & $7.157 \pm 0.096$ & $-0.082$ \\
Motion change & 40 & $7.442 \pm 0.033$ & $7.400 \pm 0.052$ & $7.394 \pm 0.075$ & $7.361 \pm 0.055$ & $-0.081$ \\
\texttt{ps\_human} & 70 & $6.944 \pm 0.096$ & $7.205 \pm 0.080$ & $6.953 \pm 0.154$ & $7.115 \pm 0.101$ & $+0.171$ \\
Style change & 60 & $6.863 \pm 0.071$ & $6.856 \pm 0.110$ & $6.773 \pm 0.064$ & $6.746 \pm 0.050$ & $-0.117$ \\
Subject addition & 60 & $8.169 \pm 0.073$ & $8.105 \pm 0.040$ & $8.182 \pm 0.072$ & $8.255 \pm 0.054$ & $+0.086$ \\
Subject removal & 57 & $7.983 \pm 0.154$ & $7.957 \pm 0.072$ & $8.091 \pm 0.137$ & $7.847 \pm 0.129$ & $-0.136$ \\
Subject replacement & 60 & $7.869 \pm 0.075$ & $7.797 \pm 0.064$ & $7.975 \pm 0.080$ & $7.796 \pm 0.106$ & $-0.073$ \\
Text change & 99 & $7.988 \pm 0.118$ & $8.157 \pm 0.113$ & $8.159 \pm 0.143$ & $7.899 \pm 0.088$ & $-0.089$ \\
Tone transfer & 40 & $7.620 \pm 0.114$ & $7.490 \pm 0.098$ & $7.559 \pm 0.109$ & $7.731 \pm 0.204$ & $+0.111$ \\
\midrule
All & 606 & $7.619 \pm 0.053$ & $7.663 \pm 0.025$ & $7.634 \pm 0.051$ & $7.572 \pm 0.036$ & $-0.047$ \\
\bottomrule
\end{tabular}
\end{table*}

\subsection{Efficiency Measurements}

All latencies of Table~\ref{tab:efficiency_overview} were measured on H100 GPUs, and each speedup is the ratio of the mean dense latency to the mean method latency over the same pairs.
Latency includes token selection, sparse-plan construction, dense evaluations, denoising, and decoding.
Model loading, conditioning loading and image saving lie outside every timer.
Baseline timing follows the corresponding implementations, with one to three timed runs and zero or one warmup.
RegionE uses its full-pipeline timer.
The relative speedup gains reported for Table~\ref{tab:efficiency_overview} are the ratio of the combination and cache-only speedups minus one, computed before rounding, so they can differ slightly from ratios of the displayed factors.

TFLOPs count model matrix products and convolutions at two operations per multiply-accumulate, including selection evaluations and cache recomputation.
Conditioning encoders, CPU mask construction, and elementary operations are excluded.

\subsection{Combination with Temporal Caching}
\label{app:output_usage}
With temporal caching, a context change refreshes the affected cache entries.
The combined rows of Table~\ref{tab:main_efficiency} apply TeaCache, TaylorSeer, or FoCa to the sparse evaluations of the online rule.

\paragraph{TaylorSeer and FoCa.}
\label{app:cache_combinations}
Dense evaluations stay outside the cache.
Compute is forced at the first sparse step, at the context switch, and at the last step.
A due dense evaluation waits for the next step on which the cache computes, for at most two steps.
At the limit the cache is forced to compute, and a wait still pending at step 26 is dropped.
The observed error, the controller's reference, and the held correction use that computed velocity, and the cache stores the computed features as the step's exact value.

\paragraph{TeaCache.}
Compute is forced at the first two sparse steps and at the last step, and the controller measures drift only on computed steps.
A due dense evaluation runs at its due step.
On a reused step, the dense residual replaces the stored residual and resets the accumulator, and the next step reuses that residual, including across a context switch.

\paragraph{Fallback to the cache alone.}
After the step-0 decision, the cost model selects cache-only execution when $x\geq x^\star=(1-k_{\mathrm{cost}}/n_c-a)/b$, where $x$ is the retained generated and source input-token count divided by the full image-token count.
Here $a+bx$ is the sparse-to-dense time ratio fitted on calibration examples (Qwen $a=0.086$, $b=0.885$ and FLUX $a=-0.048$, $b=0.874$).
The cost model uses $n_c$ computed cache evaluations and a dense-evaluation allowance $k_{\mathrm{cost}}$, giving the comparison $n_c(a+bx)+k_{\mathrm{cost}}\geq n_c$.
The reported configurations use the mean dense evaluations of \ours{} on the calibration examples, $k_{\mathrm{cost}}=2.82$ for Qwen and $k_{\mathrm{cost}}=3.32$ for FLUX.
That run takes the decision's step-0 dense evaluation as its own first evaluation. As a result, its output and its number of evaluations equal those of the cache alone.
\begin{table}[!htbp]
  \centering
  \caption{\textbf{Dense and cache-only output usage.}
Standalone \ours{} rows count dense outputs, and combination rows count cache-only outputs.
Entries are percentages within each group.}
  \label{tab:output_usage}
  \footnotesize
  \setlength{\tabcolsep}{2.5pt}
  \renewcommand{\arraystretch}{1.00}
  \begin{tabular*}{\linewidth}{@{\extracolsep{\fill}}lrrrr@{}}
  \toprule
  Method & All & Local & Intermediate & Extensive \\
  \midrule
  \multicolumn{5}{@{}l}{\textbf{Qwen-Image-Edit}} \\
  \midrule
  \ours{} & 0.0 & 0.0 & 0.0 & 0.0 \\
  \ours{} + TeaCache & 40.3 & 0.0 & 0.0 & 83.3 \\
  \ours{} + TaylorSeer & 3.8 & 0.0 & 0.0 & 7.8 \\
  \ours{} + FoCa & 3.8 & 0.0 & 0.0 & 7.8 \\
  \midrule
  \multicolumn{5}{@{}l}{\textbf{FLUX.1 Kontext}} \\
  \midrule
  \ours{} & 0.0 & 0.0 & 0.0 & 0.0 \\
  \ours{} + TeaCache & 0.0 & 0.0 & 0.0 & 0.0 \\
  \ours{} + TaylorSeer & 0.0 & 0.0 & 0.0 & 0.0 \\
  \ours{} + FoCa & 0.0 & 0.0 & 0.0 & 0.0 \\
  \bottomrule
  \end{tabular*}
\end{table}
Table~\ref{tab:output_usage} describes the configurations reported in Table~\ref{tab:efficiency_overview}.
In combination rows, the cost rule selects the cache alone for $40.3\%$ of Qwen edits with TeaCache and $3.8\%$ with TaylorSeer or FoCa, all of them extensive, and for no FLUX edit.
All percentages retain the full evaluation membership, and no local example uses a dense or cache-only output.
For Qwen, $n_c=8$ for TeaCache and $n_c=11$ for TaylorSeer and FoCa give $x^\star=0.6338$ and $0.7425$, respectively.

\paragraph{Speed--quality sweeps.}
\label{app:cache_sweeps}
Figure~\ref{fig:local_frontier} sweeps the setting of each temporal cache.
We used TeaCache thresholds 0.6, 0.8, 1.0, and 1.2 on Qwen and 0.6, 1.0, 1.6, and 2.0 on FLUX, and TaylorSeer and FoCa intervals from 3 to 6.
FoCa alone leaves the plotted range from interval 5 on both editors, and \ours{} with FoCa leaves the range at interval 6 on Qwen.

\subsection{ToCa Token Scores}
\label{app:toca_scores}
ToCa~\citep{toca} selects the tokens to recompute with a per-token score and provides more than one score.
The FLUX row of Table~\ref{tab:efficiency_overview} uses the attention score, the default of ToCa, and the Qwen row uses the key-norm score.
The attention score evaluates attention with an explicit softmax, which forms the full attention matrix.
As a result, FLUX ToCa runs at $0.91\times$ although ToCa computes $63\%$ fewer TFLOPs than dense inference.
With the key-norm score, FLUX ToCa runs at $2.32\times$ on the same 416 pairs with the same TFLOPs.
The LPIPS to the dense output is $0.049$ with the key-norm score and $0.048$ with the attention score, and the VIEScore difference of $0.070$ is not significant.
\section{Additional Experiments}
\label{app:current_benchmark_diagnostics}

\subsection{Qwen Execution Configurations}
Tables~\ref{tab:context_policies} and~\ref{tab:flux_components} separate two decisions, dense-evaluation timing and source-context selection, each marked as fixed or online.
Fixed timing gives the dense steps after initialization.
Fixed context gives the retained fraction $q$ or its predetermined schedule, while online context gives the threshold $\theta$.
The fixed-timing controls in Table~\ref{tab:context_policies} use steps 7 and 19, the tested schedule with the lowest LPIPS to the dense output.
In Table~\ref{tab:current_components}, sparse-only execution retains full selected source context.
The half-context row uses online timing.

\subsection{FLUX Execution Configurations}
\label{app:flux_components}
\begin{table}[!htbp]
\centering
\caption{\textbf{FLUX source-context and timing settings.}
All sparse rows use retained velocity correction.
The shaded row is the default \ours{} setting.}
\label{tab:flux_components}
\footnotesize
\setlength{\tabcolsep}{2pt}
\renewcommand{\arraystretch}{1.18}
\begin{tabularx}{\linewidth}{@{}>{\centering\arraybackslash\leavevmode}X>{\centering\arraybackslash\leavevmode}Xrrr@{}}
\toprule
\shortstack{Dense\\timing} & \shortstack{Source\\context} & Speedup & LPIPS$\downarrow$ & VIE$\uparrow$\\
\midrule
\multicolumn{2}{l}{Dense} & $1.000\times$ & $0$ & $5.447$\\
\shortstack{Fixed\\$4,13$} & \shortstack{Fixed\\$q=1$} & $1.626\times$ & $0.1628$ & $5.080$\\[2pt]
Online & \shortstack{Fixed\\$q=\tfrac12$} & $1.905\times$ & $0.1251$ & $5.510$\\[2pt]
\rowcolor{black!6}Online & \shortstack{Online\\$\theta=0.15$} & $1.977\times$ & $0.1259$ & $5.489$\\[2pt]
\bottomrule
\end{tabularx}
\end{table}
Table~\ref{tab:flux_components} reports the same two decisions for FLUX on the KontextBench edits of Table~\ref{tab:efficiency_overview}.
The fixed-timing rows use steps 4 and 13, the tested schedule with the lowest LPIPS to the dense output.

Fixed half context keeps the checkerboard level $q=\tfrac12$ from the first sparse step.
Online source-context selection on FLUX instead begins with half context and selects at the first later dense evaluation.

\subsection{\texorpdfstring{Four-Step Distilled Editing}{Four-Step Distilled Editing}}
\label{app:lightning}
\begin{figure}[t]
\centering
\includegraphics[width=\linewidth]{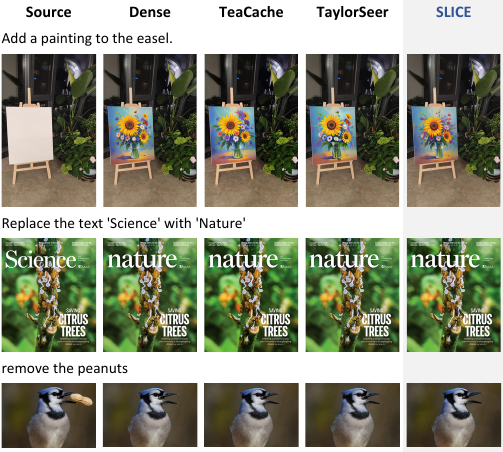}
\caption{\textbf{Four-step Lightning edits.}
\ours{} uses no velocity correction in this comparison.}
\label{fig:qualitative_lightning}
\end{figure}

Table~\ref{tab:lightning} compares four-step Lightning editing on local edits, where \ours{} uses no velocity correction.
Since no dense refresh follows step 0, no velocity correction compensates for a reduced source context, so \ours{} keeps the full source context on Lightning by default.
Starting from half source context, as in the 28-step setting, raises the speedup to $1.76\times$, with VIEScore $7.192$ against $7.313$ for dense inference.
\ours{} outpaces both temporal caches locally, while the caches are faster on more extensive edits.
Figure~\ref{fig:qualitative_lightning} shows object and text edits.

\begin{table}[t]
\centering
\caption{\textbf{Four-step distilled editing on local edits.}
$^\dagger$Without velocity correction. $^\ddagger$With half source context.}
\label{tab:lightning}
\small
\setlength{\tabcolsep}{3pt}
\begin{tabularx}{\linewidth}{Xrrrr}
\toprule
Method & Time (s)$\downarrow$ & Speedup & LPIPS$\downarrow$ & VIE$\uparrow$\\
\midrule
Dense & 2.62 & $1.000\times$ & 0.0000 & 7.313\\
TeaCache & 2.13 & $1.233\times$ & 0.0167 & 7.454\\
TaylorSeer & 1.99 & $1.320\times$ & 0.0123 & 7.449\\
\rowcolor{black!6}\textbf{\ours{}}$^\dagger$ & 1.58 & $1.655\times$ & 0.0631 & 7.316\\
\textbf{\ours{}}$^{\dagger\ddagger}$ & 1.49 & $1.761\times$ & 0.0970 & 7.192\\
\bottomrule
\end{tabularx}
\end{table}

\subsection{PIE-Bench Evaluation}
\label{app:piebench}
We also evaluated both editors on PIE-Bench~\citep{pnpinversion}, which pairs each of 700 images in ten editing types with an editing instruction and an annotated edit mask.
\ours{} used the settings of Table~\ref{tab:efficiency_overview} on both editors without change, and no parameter was selected on PIE-Bench.
The editors generated $1024\times1024$ outputs from the $512\times512$ sources, and VIEScore used GPT-4.1 mini as in the other supplementary results.
Following PIE-Bench, background metrics compare the output, resized to $512\times512$, with the source outside the annotated mask.
These metrics use the 556 images whose mask covers less than $99\%$ of the image, since the other images have no background.

\begin{table}[!htbp]
\centering
\caption{\textbf{PIE-Bench results.}
Background metrics compare each output with the source outside the annotated edit mask and exclude images whose mask covers the whole image.
Speedup is relative to dense inference.}
\label{tab:piebench}
\footnotesize
\setlength{\tabcolsep}{2.5pt}
\begin{tabularx}{\linewidth}{Xrrrrrr}
\toprule
& & & & \multicolumn{3}{c}{Background}\\
\cmidrule(l){5-7}
Method & Time (s)$\downarrow$ & Speedup & VIE$\uparrow$ & PSNR$\uparrow$ & LPIPS$\downarrow$ & SSIM$\uparrow$\\
\midrule
\multicolumn{7}{l}{\textbf{Qwen-Image-Edit}}\\
Dense & 31.08 & $1.000\times$ & 7.425 & 24.86 & 0.1484 & 0.834\\
\rowcolor{black!6}\textbf{\ours{}} & 19.40 & $1.602\times$ & 7.362 & 22.72 & 0.1597 & 0.817\\
\midrule
\multicolumn{7}{l}{\textbf{FLUX.1 Kontext}}\\
Dense & 13.66 & $1.000\times$ & 6.044 & 29.06 & 0.0719 & 0.928\\
\rowcolor{black!6}\textbf{\ours{}} & 7.71 & $1.771\times$ & 6.001 & 26.72 & 0.0895 & 0.890\\
\bottomrule
\end{tabularx}
\end{table}
Table~\ref{tab:piebench} shows that \ours{} keeps VIEScore comparable to dense inference on both editors, with $1.602\times$ and $1.771\times$ speedups on Qwen and FLUX.
The speedup is largest for object removal, with $2.07\times$ on Qwen and $2.31\times$ on FLUX, and smallest for style changes, with $1.26\times$ and $1.28\times$, where $U$ covers most of the image.

\begin{table}[!htbp]
\centering
\caption{\textbf{Coverage of the edit region on PIE-Bench.}
Recall is the share of the annotated mask or of the changed tokens that the update tokens $U$ cover.
Precision is the share of $U$ inside the mask, and Outside is the share of the changed tokens outside the mask.
Values are means over images in percent, with medians in parentheses.}
\label{tab:piebench_coverage}
\footnotesize
\setlength{\tabcolsep}{3pt}
\begin{tabularx}{\linewidth}{Xrrrr}
\toprule
& \multicolumn{2}{c}{Annotated mask} & \multicolumn{2}{c}{Changed tokens}\\
\cmidrule(lr){2-3}\cmidrule(l){4-5}
Editor & Recall & Precision & Outside & Recall\\
\midrule
Qwen & 84.3 (93.9) & 57.8 (65.1) & 36.4 (28.2) & 83.5 (94.3)\\
FLUX & 66.4 (73.4) & 63.1 (69.8) & 25.9 (16.2) & 79.9 (87.6)\\
\bottomrule
\end{tabularx}
\end{table}
\paragraph{Coverage of the edit region.}
Table~\ref{tab:piebench_coverage} reports how much of the annotated mask and of the changed tokens the update tokens $U$ cover on the 556 images.
We count a token as changed when the mean absolute difference between the dense output and the source exceeds $0.06$ on a $[0,1]$ scale.
$U$ covers most of the mask on Qwen and less on FLUX, with mean recalls of $84.3\%$ and $66.4\%$.
The annotated mask and the region that the editor changes also differ, since a mask can cover a whole object while the editor changes only part of the object.
For example, the mask for ``Make the frame of the bike rusty'' covers the bicycle, $54.7\%$ of the image, while dense inference on FLUX changes $6.9\%$ of the tokens, all inside the mask.
On FLUX, $U$ covers $14.9\%$ of the image, all inside the mask, and therefore only $27.2\%$ of the mask but $70.8\%$ of the changed tokens.
Against the changed tokens, the mean recall of $U$ is $83.5\%$ on Qwen and $79.9\%$ on FLUX.

\paragraph{Background preservation.}
Background preservation is lower for \ours{} than for dense inference, with PSNR $22.72$ against $24.86$ on Qwen and $26.72$ against $29.06$ on FLUX.
Most of the drop comes from images where dense inference reproduces the background almost exactly.
Images with a dense background PSNR of at least 35\,dB account for $81.2\%$ (Qwen) and $74.9\%$ (FLUX) of the summed PSNR drop.
Outside $U$, positions follow the corrected source trajectory, and the velocity correction from the latest dense evaluation stays fixed until the next one (Section~\ref{sec:velocity_correction}).
When dense inference keeps the background, this fixed correction leaves a small residual, and PSNR falls by several decibels because the dense error is close to zero.

To test this explanation on FLUX, we held the positions outside $U$ exactly on the source trajectory after every update and kept all other settings.
On 40 images sampled at random from those with a dense background PSNR of at least 35\,dB, the background PSNR rose from $33.37$ to $39.84$, against $39.08$ for dense inference.
SSIM rose from $0.934$ to $0.987$, against $0.988$.
Pooled over the background pixels inside $U$, PSNR rose only from $28.49$ to $31.19$\,dB, against $33.24$\,dB for dense inference.
VIEScore on these images was $5.118$ with the held positions, $5.390$ for \ours{}, and $5.145$ for dense inference.
These images were selected where dense inference keeps the background, which favors holding.
On other edits, the correction lets positions outside $U$ follow the changes that the dense editor makes beyond the edit region (Section~\ref{sec:velocity_correction}).

\subsection{Comparison with Regional Computation}
\label{app:regione_velocity_cache}
RegionE~\citep{regione} in Table~\ref{tab:efficiency_overview} combines regional computation with a velocity cache, while \ours{} is purely spatial, so a direct comparison of the two mixes spatial and temporal acceleration.
We therefore compare \ours{} with RegionE without the velocity cache, and \ours{} with TeaCache with RegionE, on the benchmarks of Table~\ref{tab:efficiency_overview} and on PIE-Bench.
SpotEdit, which has no velocity cache, gives a second example of regional computation alone.

\paragraph{Regional computation.}
In \emph{regional computation}, RegionE evaluates the first six of the 28 steps on all tokens and selects an edited region at the sixth step.
Later steps compute only the edited region, except a refresh at step 16 and the last two steps, which use all tokens.
In these regional steps, the queries of the region attend to all tokens, and the keys and values outside the region come from the latest step on all tokens.
\ours{} instead shortens queries, keys and values.
The \emph{velocity cache} skips the transformer at some regional steps and reuses the latest computed velocity, scaled by a fitted decay factor, until the accumulated decay exceeds a threshold.
To measure the regional computation alone, we set this threshold to zero, which disables the reuse, and kept all other settings.
Every step then evaluated the transformer.
SpotEdit~\citep{spotedit} computes only the edited region in the same way, with the first four steps and steps 14 and 23 on all tokens, and evaluates the transformer at every step.

\paragraph{GEdit-Bench and KontextBench.}
On FLUX, RegionE with the velocity cache gives a $2.60\times$ speedup and an LPIPS of $0.0274$ in this run, close to the $2.57\times$ and $0.0261$ in Table~\ref{tab:efficiency_overview}.

\begin{table}[!htbp]
\centering
\caption{\textbf{RegionE with and without the velocity cache.}
Speedup is relative to dense inference, and the groups are the update-ratio groups of Table~\ref{tab:efficiency_overview}(b).
SpotEdit has no velocity cache.
The SpotEdit and \ours{} rows are those of Table~\ref{tab:efficiency_overview}.
$^\dagger$Without the velocity cache.}
\label{tab:regione_velocity_cache}
\footnotesize
\setlength{\tabcolsep}{2.5pt}
\begin{tabularx}{\linewidth}{Xrrrrr}
\toprule
& \multicolumn{4}{c}{Speedup$\uparrow$} & \\
\cmidrule(lr){2-5}
Method & All & Local & Intermediate & Extensive & LPIPS$\downarrow$\\
\midrule
\multicolumn{6}{l}{\textbf{Qwen-Image-Edit}}\\
SpotEdit & 1.63 & 1.76 & 1.65 & 1.54 & 0.1837\\
RegionE & 2.05 & 2.17 & 2.07 & 1.96 & 0.0457\\
RegionE$^\dagger$ & 1.55 & 1.70 & 1.58 & 1.45 & 0.0442\\
\midrule
\rowcolor{black!6}\textbf{\ours{}} & 1.61 & 2.24 & 1.76 & 1.31 & 0.1295\\
\midrule
\multicolumn{6}{l}{\textbf{FLUX.1 Kontext}}\\
SpotEdit & 1.66 & 1.73 & 1.54 & 1.50 & 0.0453\\
RegionE & 2.60 & 2.62 & 2.57 & 2.59 & 0.0274\\
RegionE$^\dagger$ & 1.75 & 1.76 & 1.73 & 1.75 & 0.0226\\
\midrule
\rowcolor{black!6}\textbf{\ours{}} & 1.98 & 2.35 & 1.63 & 1.28 & 0.1259\\
\bottomrule
\end{tabularx}
\end{table}
Table~\ref{tab:regione_velocity_cache} reports the speedups in the update-ratio groups of Table~\ref{tab:efficiency_overview}(b) and the LPIPS to the dense output.
Without the velocity cache, RegionE reaches $1.55\times$ on Qwen and $1.75\times$ on FLUX, against $1.61\times$ and $1.98\times$ for \ours{}, which uses no temporal cache.
The velocity cache therefore multiplies the speedup of RegionE by $1.32$ on Qwen and $1.49$ on FLUX.
SpotEdit reaches $1.63\times$ on Qwen and $1.66\times$ on FLUX.

On local edits, \ours{} is faster than SpotEdit and RegionE without the velocity cache, with $2.24\times$ against $1.76\times$ and $1.70\times$ on Qwen and $2.35\times$ against $1.73\times$ and $1.76\times$ on FLUX.
On extensive edits, RegionE without the velocity cache is faster, with $1.45\times$ against $1.31\times$ on Qwen and $1.75\times$ against $1.28\times$ on FLUX.
SpotEdit is also faster than \ours{} on extensive edits, with $1.54\times$ on Qwen and $1.50\times$ on FLUX.
From extensive to local edits, the speedup of SpotEdit increases by $14\%$ on Qwen and $15\%$ on FLUX.
The groups follow the update ratio of \ours{}, while RegionE selects the edited region by a separate criterion.
In the local, intermediate and extensive groups, this region covers on average $20.4\%$, $39.9\%$ and $62.6\%$ of the image on Qwen and $24.6\%$, $35.3\%$ and $32.6\%$ on FLUX.
On FLUX, the region therefore changes little across the groups, and so does the speedup of RegionE.
On Qwen, the region grows from the local to the extensive group, but the speedup without the velocity cache increases by only $17\%$ from extensive to local edits, against $71\%$ for \ours{}.
We attribute this smaller increase to the nine steps on all tokens and to the full-length key/value sequence of regional prediction (Section~\ref{sec:intro}).
\paragraph{PIE-Bench.}
\label{app:regione_piebench}
We ran RegionE with and without the velocity cache on all 700 PIE-Bench pairs of Appendix~\ref{app:piebench}.
Both configurations started from the noise, prompt embeddings and source latents of the dense outputs in Table~\ref{tab:piebench}.
Table~\ref{tab:piebench_regione} adds both configurations to Table~\ref{tab:piebench}.
RegionE keeps the background at the level of dense inference on both editors, with PSNR $25.12$ against $24.86$ on Qwen and $29.01$ against $29.06$ on FLUX, while \ours{} reaches $22.72$ and $26.72$.
The LPIPS of RegionE to the dense output is $0.051$ on Qwen and $0.032$ on FLUX, against $0.180$ and $0.144$ for \ours{}.
VIEScore stays within $0.1$ of dense inference for every configuration.

\begin{table*}[t]
\centering
\caption{\textbf{RegionE on PIE-Bench.}
Acceleration type marks spatial acceleration and temporal skips, which replace transformer evaluations with an earlier output, as the velocity cache of RegionE and TeaCache do.
The other columns are those of Table~\ref{tab:piebench}, and the Dense and \ours{} rows repeat that table.
The TeaCache thresholds are $0.2$ on Qwen and $0.6$ on FLUX.
$^\dagger$Without the velocity cache.}
\label{tab:piebench_regione}
\footnotesize
\setlength{\tabcolsep}{5pt}
\begin{tabular}{@{}lccrrrrrr@{}}
\toprule
& \multicolumn{2}{c}{Acceleration type} & & & & \multicolumn{3}{c}{Background}\\
\cmidrule(lr){2-3}\cmidrule(l){7-9}
Method & Spatial & Temporal skip & Time (s)$\downarrow$ & Speedup & VIE$\uparrow$ & PSNR$\uparrow$ & LPIPS$\downarrow$ & SSIM$\uparrow$\\
\midrule
\multicolumn{9}{l}{\textbf{Qwen-Image-Edit}}\\
Dense & \nocheck & \nocheck & 31.08 & $1.000\times$ & 7.425 & 24.86 & 0.1484 & 0.834\\
\midrule
RegionE$^\dagger$ & \spatialcheck & \nocheck & 20.58 & $1.510\times$ & 7.328 & 25.06 & 0.1489 & 0.838\\
\rowcolor{black!6}\textbf{\ours{}} & \spatialcheck & \nocheck & 19.40 & $1.602\times$ & 7.362 & 22.72 & 0.1597 & 0.817\\
\midrule
RegionE & \spatialcheck & \temporalcheck & 15.48 & $2.008\times$ & 7.378 & 25.12 & 0.1489 & 0.839\\
\rowcolor{black!6}\textbf{\ours{}} + TeaCache & \spatialcheck & \temporalcheck & 12.66 & $2.454\times$ & 7.349 & 22.73 & 0.1594 & 0.818\\
\midrule
\multicolumn{9}{l}{\textbf{FLUX.1 Kontext}}\\
Dense & \nocheck & \nocheck & 13.66 & $1.000\times$ & 6.044 & 29.06 & 0.0719 & 0.928\\
\midrule
RegionE$^\dagger$ & \spatialcheck & \nocheck & 8.15 & $1.677\times$ & 5.992 & 28.96 & 0.0724 & 0.927\\
\rowcolor{black!6}\textbf{\ours{}} & \spatialcheck & \nocheck & 7.71 & $1.771\times$ & 6.001 & 26.72 & 0.0895 & 0.890\\
\midrule
RegionE & \spatialcheck & \temporalcheck & 5.40 & $2.528\times$ & 6.026 & 29.01 & 0.0720 & 0.927\\
\rowcolor{black!6}\textbf{\ours{}} + TeaCache & \spatialcheck & \temporalcheck & 4.00 & $3.411\times$ & 6.092 & 26.54 & 0.0908 & 0.889\\
\bottomrule
\end{tabular}
\end{table*}

\begin{table}[!htbp]
\centering
\caption{\textbf{Speedup by annotated mask area on PIE-Bench.}
Columns group the pairs by the share of the image that the annotated edit mask covers.
Rows follow Table~\ref{tab:piebench_regione}.
$^\dagger$Without the velocity cache.}
\label{tab:piebench_groups}
\footnotesize
\setlength{\tabcolsep}{3pt}
\begin{tabularx}{\linewidth}{Xrrrrr}
\toprule
Mask area & $<1/3$ & $1/3$--$2/3$ & $2/3$--$99\%$ & Full & All\\
Pairs & 337 & 157 & 62 & 144 & 700\\
\midrule
\multicolumn{6}{l}{\textbf{Qwen-Image-Edit}}\\
RegionE$^\dagger$ & 1.59 & 1.49 & 1.41 & 1.40 & 1.51\\
\rowcolor{black!6}\textbf{\ours{}} & 1.85 & 1.56 & 1.35 & 1.34 & 1.60\\
\midrule
RegionE & 2.07 & 1.99 & 1.93 & 1.92 & 2.01\\
\rowcolor{black!6}\textbf{\ours{}} + TeaCache & 2.71 & 2.42 & 2.16 & 2.13 & 2.45\\
\midrule
\multicolumn{6}{l}{\textbf{FLUX.1 Kontext}}\\
RegionE$^\dagger$ & 1.82 & 1.65 & 1.56 & 1.48 & 1.68\\
\rowcolor{black!6}\textbf{\ours{}} & 2.11 & 1.69 & 1.56 & 1.40 & 1.77\\
\midrule
RegionE & 2.61 & 2.51 & 2.46 & 2.40 & 2.53\\
\rowcolor{black!6}\textbf{\ours{}} + TeaCache & 3.74 & 3.34 & 3.06 & 3.02 & 3.41\\
\bottomrule
\end{tabularx}
\end{table}

\paragraph{Mask area.}
Table~\ref{tab:piebench_groups} groups the pairs by the area of the annotated edit mask, a grouping that no method selects.
On masks below one third of the image, \ours{} is faster than RegionE without the velocity cache, with $1.85\times$ against $1.59\times$ on Qwen and $2.11\times$ against $1.82\times$ on FLUX.
On full masks, RegionE without the velocity cache is faster, with $1.40\times$ against $1.34\times$ on Qwen and $1.48\times$ against $1.40\times$ on FLUX.
On FLUX, the updated share of the image grows with the mask for both methods, from $24\%$ to $74\%$ for $U$ and from $26\%$ to $76\%$ for the RegionE region.
With this similar growth, the speedup of \ours{} increases by $51\%$ from full masks to masks below one third, and that of RegionE without the velocity cache by $23\%$.
On Qwen, the two increases are $38\%$ and $14\%$.
These increases agree with the attribution above, under a grouping that does not depend on \ours{}.

\paragraph{Combination with TeaCache.}
Since \ours{} combines with temporal caches (Appendix~\ref{app:output_usage}), we also ran \ours{} with TeaCache on the same pairs, at the TeaCache threshold $0.2$ on Qwen and $0.6$ on FLUX.
Tables~\ref{tab:piebench_regione} and~\ref{tab:piebench_groups} include these runs.
On Qwen, the combination reaches a VIEScore of $7.349$ at $2.45\times$, which does not differ significantly from RegionE at $2.01\times$.
On FLUX, the combination reaches $6.092$ at $3.41\times$, against $6.026$ for RegionE at $2.53\times$.
On both editors, the combination is faster than RegionE in every mask-area group, and the background stays at the level of \ours{}.
\subsection{All KontextBench Categories}
\label{app:kontext_full}
Table~\ref{tab:efficiency_overview} evaluates FLUX on the 416 local-edit pairs of KontextBench.
The full benchmark holds 1,026 pairs in five categories, namely local, global and text editing, which are instruction editing, and character reference and style reference, which are reference-driven generation.
A reference task renders the subject or the style of the source image in new content, as in ``this girl sailing near a lighthouse'' or ``a house in the woods in this style''.
We ran \ours{} and \ours{} with TeaCache in the configurations of Table~\ref{tab:efficiency_overview} on the other 610 pairs.
On these pairs, the dense outputs, the dense latencies and the RegionE outputs come from a separate run, and each output was judged once with the judge of Table~\ref{tab:efficiency_overview}.
On one global-edit pair, the token selection found no valid update set, and both \ours{} configurations count there with the dense output and the dense latency.

\begin{table}[!htbp]
\centering
\caption{\textbf{All KontextBench categories with FLUX.}
VIE denotes VIEScore, Spd.\ the speedup over dense inference, and +TeaCache \ours{} with TeaCache.
The first block holds the instruction-editing categories, and the second block the reference categories.
Local-edit VIEScores are from Table~\ref{tab:efficiency_overview}(a).
$^*$The paired difference to dense inference is significant (95\% bootstrap interval over source images).}
\label{tab:kontext_full}
\footnotesize
\setlength{\tabcolsep}{2pt}
\begin{tabularx}{\linewidth}{>{\raggedright\arraybackslash}Xrrrrrrr}
\toprule
& Dense & \multicolumn{2}{c}{RegionE} & \multicolumn{2}{c}{\ours{}} & \multicolumn{2}{c}{+TeaCache}\\
\cmidrule(lr){2-2}\cmidrule(lr){3-4}\cmidrule(lr){5-6}\cmidrule(l){7-8}
Category (pairs) & VIE & VIE & Spd. & VIE & Spd. & VIE & Spd.\\
\midrule
Local (416) & 5.707 & 5.712 & 2.57 & 5.684 & 1.97 & 5.605 & 3.85\\
Global (262) & 6.215 & 6.186 & 2.33 & 6.131 & 1.38 & 6.174 & 3.10\\
Text (92) & 6.944 & 7.052 & 2.59 & 6.916 & 1.67 & 6.679 & 3.46\\
Editing, all (770) & 6.028 & 6.034 & 2.48 & 5.983 & 1.69 & 5.927 & 3.52\\
\midrule
Style reference (63) & 6.266 & 5.948 & 2.31 & 5.788 & 1.43 & 5.685 & 3.29\\
Character reference (193) & 6.382 & 6.347 & 2.31 & 5.934$^*$ & 1.42 & 5.783$^*$ & 3.19\\
Reference, all (256) & 6.353 & 6.249 & 2.31 & 5.898$^*$ & 1.42 & 5.759$^*$ & 3.21\\
\midrule
All categories (1026) & 6.109 & 6.087 & 2.44 & 5.962$^*$ & 1.61 & 5.885$^*$ & 3.43\\
\bottomrule
\end{tabularx}
\end{table}

Table~\ref{tab:kontext_full} reports VIEScore and speedup per category.
Over the 770 pairs of the three instruction-editing categories, \ours{} reaches a VIEScore of $5.983$ against $6.028$ for dense inference at a $1.69\times$ speedup, and no editing category shows a significant difference.
Global edits select most tokens, with a median update ratio of $0.89$, so the speedup there is $1.38\times$.
On the 256 reference pairs, the VIEScore of \ours{} is $5.898$ against $6.353$ at a $1.42\times$ speedup, and the difference is significant on character reference.
Over all 1,026 pairs, \ours{} reaches $5.962$ against $6.109$ at $1.61\times$.
\ours{} with TeaCache follows the same pattern, with $5.927$ on instruction editing and $5.759$ on reference generation.

Table~\ref{tab:kontext_full_dist} shows how the per-pair VIEScore changes against dense inference.
In the instruction-editing categories, the shares of pairs scored at least one point lower and at least one point higher are close for both \ours{} and RegionE, for example $10.3\%$ and $9.4\%$ for \ours{} on local edits.
In the reference categories, lower scores dominate, with $38.1\%$ against $17.5\%$ for \ours{} on style reference and $30.1\%$ against $17.6\%$ on character reference.

\begin{table}[t]
\centering
\caption{\textbf{Per-pair VIEScore changes on KontextBench with FLUX.}
Values are the shares of pairs, in percent, whose VIEScore is at least one point lower or at least one point higher than that of dense inference.}
\label{tab:kontext_full_dist}
\footnotesize
\setlength{\tabcolsep}{3pt}
\begin{tabularx}{\linewidth}{Xrrrr}
\toprule
& \multicolumn{2}{c}{RegionE} & \multicolumn{2}{c}{\ours{}}\\
\cmidrule(lr){2-3}\cmidrule(l){4-5}
Category (pairs) & Lower & Higher & Lower & Higher\\
\midrule
Local (416) & 4.8 & 6.7 & 10.3 & 9.4\\
Global (262) & 17.2 & 17.2 & 22.1 & 20.6\\
Text (92) & 18.5 & 21.7 & 18.5 & 20.7\\
Editing, all (770) & 10.6 & 12.1 & 15.3 & 14.5\\
\midrule
Style reference (63) & 31.7 & 14.3 & 38.1 & 17.5\\
Character reference (193) & 20.2 & 19.2 & 30.1 & 17.6\\
Reference, all (256) & 23.0 & 18.0 & 32.0 & 17.6\\
\bottomrule
\end{tabularx}
\end{table}

We attribute this loss to a premise of \ours{} that reference tasks break.
Positions outside $U$ follow the corrected source trajectory, which assumes that the edited image keeps the layout of the source there.
A reference task instead renders new content around the subject, and LPIPS to the dense output has a median of $0.385$ on the reference pairs against $0.169$ on global and text edits.
The loss is largest when the selection at step 0 marks little of the image.
On the 41 reference pairs with an update ratio below $1/3$, \ours{} scores $5.497$ against $6.612$ for dense inference, while global and text edits with such update ratios show no loss.
Both VIEScore components fall on the reference pairs, semantic consistency from $6.953$ to $6.633$ and perceptual quality from $6.535$ to $6.016$.
RegionE, which selects the region after six steps on all tokens and recomputes all tokens at three later steps, scores $6.249$ on these pairs.
Reference-driven generation therefore lies outside the scope of \ours{}, which targets instruction editing.
\subsection{Online Timing at a Matched Budget}
\label{app:fixed_budget}
\begin{table*}[t]
\centering
\caption{\textbf{Online timing against a fixed schedule at nearly the same budget.}
Both configurations keep half of the source context.
Dense evaluations are the mean numbers of later dense evaluations per edit.
$\Delta$VIE is the VIEScore of the fixed schedule minus that of online timing, with the 95\% bootstrap interval over source images.
Local edits are the local group of Table~\ref{tab:efficiency_overview}(b).
Speedup and LPIPS of both timings were computed together, so the Qwen online values differ from Table~\ref{tab:current_components} in the last digit.}
\label{tab:fixed_budget}
\footnotesize
\setlength{\tabcolsep}{4pt}
\begin{tabularx}{\linewidth}{Xrrrrr}
\toprule
& & & & \multicolumn{2}{c}{$\Delta$VIE}\\
\cmidrule(l){5-6}
Timing & Dense evaluations & Speedup & LPIPS$\downarrow$ & All edits & Local edits\\
\midrule
\multicolumn{6}{l}{\textbf{Qwen-Image-Edit on GEdit-Bench}}\\
Fixed schedule & 2.65 & $1.585\times$ & 0.1422 & $-0.066$ [$-0.180$, $+0.046$] & $-0.206$ [$-0.407$, $-0.018$]\\
\rowcolor{black!6}\textbf{Online} & 2.59 & $1.591\times$ & 0.1282 & -- & --\\
\midrule
\multicolumn{6}{l}{\textbf{FLUX.1 Kontext on KontextBench}}\\
Fixed schedule & 3.46 & $1.909\times$ & 0.1600 & $-0.194$ [$-0.369$, $-0.020$] & $-0.318$ [$-0.535$, $-0.110$]\\
\rowcolor{black!6}\textbf{Online} & 3.47 & $1.905\times$ & 0.1251 & -- & --\\
\bottomrule
\end{tabularx}
\end{table*}
Table~\ref{tab:current_components} changes the timing of later dense evaluations together with the source context.
To isolate the timing, we compared online timing with a fixed schedule that uses nearly the same mean number of later dense evaluations.
Both configurations kept the update tokens, the generated context, the velocity correction and half of the source context for all steps, so only the steps of the later dense evaluations differed.
The online configuration is the half-context row of Table~\ref{tab:current_components} for Qwen and of Table~\ref{tab:flux_components} for FLUX.
The fixed schedule matched the mean number of later dense evaluations of \ours{} in Table~\ref{tab:efficiency_overview}, $2.65$ on GEdit-Bench and $3.46$ on KontextBench.
Each pair received the integer just below or just above this mean through a fixed random permutation that ignores the pair content.
The evaluations were spaced evenly over steps 1 to 27, for example at steps 8, 14 and 20 for three evaluations.

Table~\ref{tab:fixed_budget} compares the two timings.
At nearly the same number of dense evaluations, both run at similar speeds.
The fixed schedule moves the output further from the dense output, with LPIPS rising from $0.1282$ to $0.1422$ on Qwen and from $0.1251$ to $0.1600$ on FLUX.
The VIEScore of the fixed schedule is lower by $0.194$ on all FLUX edits, and by $0.206$ and $0.318$ on the local edits of Qwen and FLUX, while the difference of $0.066$ on all Qwen edits is not significant.
The online controller places more dense evaluations on local edits, $3.59$ per edit on Qwen and $3.77$ on FLUX against $2.65$ and $3.46$ for the fixed schedule, and fewer on extensive edits, $1.87$ and $2.53$ against $2.66$ and $3.51$.
\section{Video-to-Video Editing}
\label{app:video}
\begin{figure}[t]
  \centering
  \includegraphics[width=\linewidth]{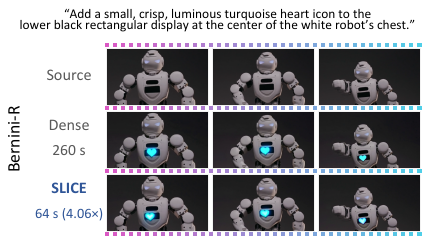}
  \caption{\textbf{Video-to-video editing.}
The rows show matched frames from the source, dense, and \ours{} videos.
With 40 denoising steps on an H100, dense inference takes 260\,s and \ours{} takes 64\,s (4.06$\times$).}
  \label{fig:video}
\end{figure}

We applied \ours{} to video-to-video editing with Bernini-R~\citep{bernini}, using the 1.3B model.
We chose Bernini-R, the renderer of Bernini, since Bernini~\citep{bernini} reports state-of-the-art results on video generation and editing benchmarks and Bernini-R places the source latents in the token sequence of the transformer, as Qwen-Image-Edit and FLUX.1 Kontext do.
\ours{} therefore applies to Bernini-R without retraining.
Figure~\ref{fig:video} shows a simple configuration on one 81-frame clip at $480\times848$, and Appendix~\ref{app:video_five} evaluates Bernini-R with SLICE on the full public release of FiVE-Bench.
In the configuration of Figure~\ref{fig:video}, step~0 was dense and selected the three token sets once for the whole clip, with the update tokens at the same spatial positions in every frame.
The remaining 39 of the 40 denoising steps were sparse and used neither dense evaluations nor velocity correction.

\subsection{Evaluation on FiVE-Bench}
\label{app:video_five}
\begin{table}[!htbp]
\centering
\caption{\textbf{FiVE-Bench video editing with Bernini-R.}
FiVE-Acc measures edit success, and CLIP the CLIP score of the whole frame and of the edited region.
Background PSNR and SSIM compare the background with the source video.
Means over all 419 released edits.}
\label{tab:video_five}
\scriptsize
\setlength{\tabcolsep}{2pt}
\begin{tabularx}{\linewidth}{>{\raggedright\arraybackslash}Xrrrrrr}
\toprule
& & & \multicolumn{2}{c}{CLIP} & \multicolumn{2}{c}{Background}\\
\cmidrule(lr){4-5}\cmidrule(l){6-7}
Method & Speedup & FiVE-Acc$\uparrow$ & Whole$\uparrow$ & Edit$\uparrow$ & PSNR$\uparrow$ & SSIM$\uparrow$\\
\midrule
Dense & $1.00\times$ & 0.568 & 26.75 & 20.95 & 25.07 & 0.839\\
\midrule
\textbf{\ours{}} & $2.34\times$ & 0.550 & 26.73 & 20.85 & 24.79 & 0.840\\
\textbf{\mbox{+ TeaCache}} & $3.42\times$ & 0.547 & 26.81 & 20.94 & 25.11 & 0.842\\
\midrule
\textbf{\ours{}(fast)} & $3.26\times$ & 0.551 & 26.54 & 20.55 & 24.34 & 0.833\\
\textbf{\mbox{+ TeaCache}} & $4.28\times$ & 0.531 & 26.64 & 20.58 & 24.92 & 0.838\\
\bottomrule
\end{tabularx}
\end{table}
We evaluated Bernini-R on all 419 edits in the public release of FiVE-Bench~\citep{five}.
For each edit, all methods used the same source frames, instruction and random seed, and ran for 40 denoising steps at the native resolution.
FiVE-Acc uses the benchmark's Qwen2.5-VL-7B-Instruct judge.
Speedup is the ratio of mean dense latency to mean method latency on matched H100 GPUs.
Timings include step~0, VAE decoding and, for \ours{}, source optical flow.

\ours{} selects the update tokens at step~0 and refreshes its velocity correction when the accumulated estimate of correction error reaches a threshold.
At step~0 and each refresh, it compares two dense velocity predictions, one for the edit prompt and one for the preservation prompt.
Source optical flow aligns the edit evidence across three adjacent latent frames so the controller can take the median along each track.
Where evidence for an edit is weak, subsequent sparse updates give more weight to the most recent dense edit velocity.
The fast variant keeps the same update tokens and narrows the spatial margin of their context from four tokens to one within each frame.
We calibrated the fast variant's threshold on 40 DAVIS edits~\citep{davis} from videos disjoint from FiVE-Bench, separately with and without TeaCache~\citep{teacache}.
In each case, its mean number of dense refreshes after step~0 was within $0.10$ per edit of the corresponding standard variant.

Table~\ref{tab:video_five} shows that \ours{} and its fast variant achieve $2.34\times$ and $3.26\times$ speedups over dense inference.
Adding TeaCache raises these speedups to $3.42\times$ and $4.28\times$, respectively.
The fastest setting remains close to dense inference on edited-region CLIP ($20.58$ versus $20.95$) and background SSIM ($0.838$ versus $0.839$), with little lower but competitive FiVE-Acc ($0.531$ versus $0.568$).
Please refer to the supplementary homepage for additional qualitative samples on video.

\section{Additional Qualitative Results}
\label{app:qualitative_current}
\subsection{Additional Qualitative Cases}
Figure~\ref{fig:additional_qualitative_u} compares the outputs of the methods in Table~\ref{tab:efficiency_overview} on four local edits per editor, which add, remove and replace objects and change text or color.
The last column overlays the update tokens $U$ of \ours{} in blue, with $|U|/N$ above.
On these edits, \ours{} and \ours{} with TeaCache stay close to the dense outputs, and $U$ covers the edited objects.

\subsection{Additional Failure Cases}
Figure~\ref{fig:qualitative_failures} shows three remaining failures, from top to bottom.
Qwen changes the car's front-end shape when only its body color should change.
FLUX loses the plushie's facial details when moving it onto a skateboard.
In the text-removal example, faint lettering remains at the top and bottom of the \ours{} output.
Figure~\ref{fig:selection_failures} shows the two failures of Section~\ref{sec:limitations}.

\clearpage
\onecolumn

\noindent\begin{minipage}{\linewidth}
\centering
\includegraphics[width=0.9\linewidth]{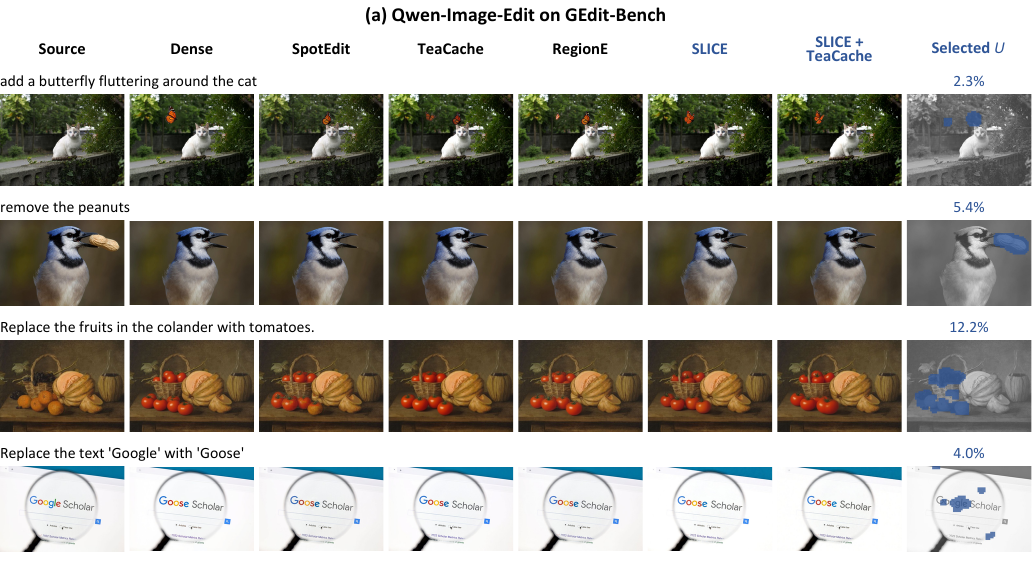}
\captionof{figure}{\textbf{Additional qualitative comparisons.}
(a) Qwen-Image-Edit, one local edit per row.}
\label{fig:additional_qualitative_u}
\end{minipage}

\noindent\begin{minipage}{\linewidth}
\centering
\includegraphics[width=0.9\linewidth]{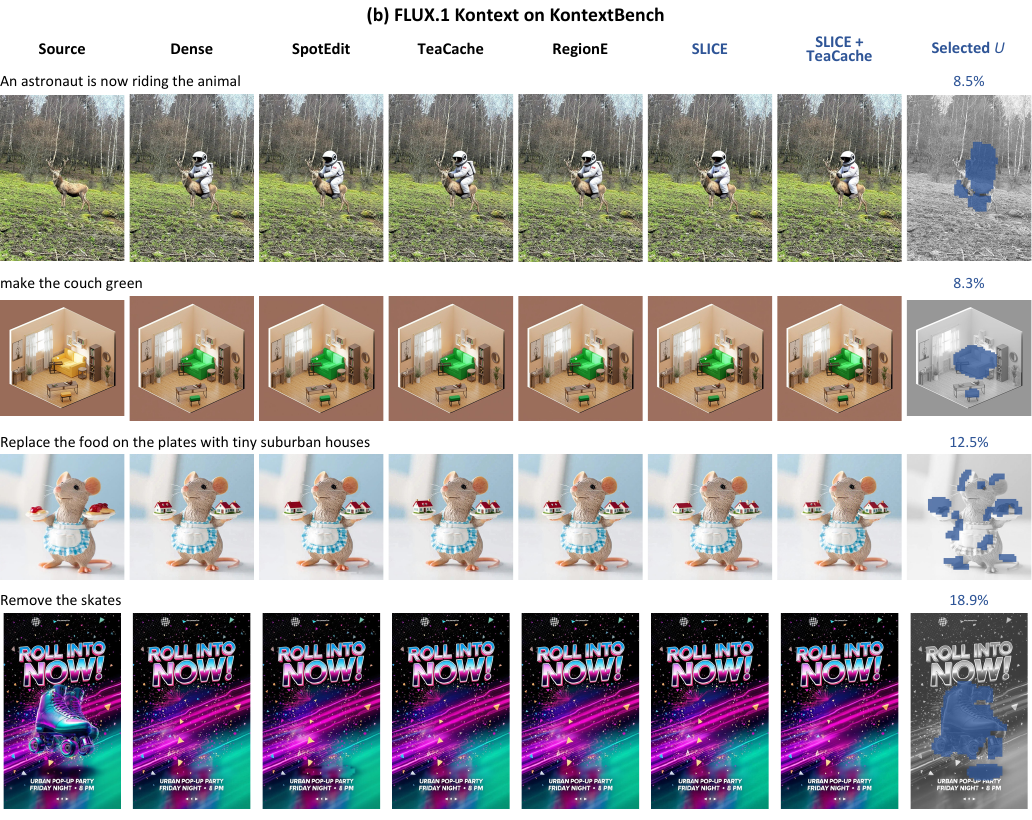}
\captionsetup{type=figure}
\ContinuedFloat
\caption{\textbf{Additional qualitative comparisons (continued).}
(b) FLUX.1 Kontext, with the same columns.}
\end{minipage}

\clearpage

\par\medskip
\noindent\begin{minipage}{\linewidth}
\centering
\includegraphics[width=.64\linewidth]{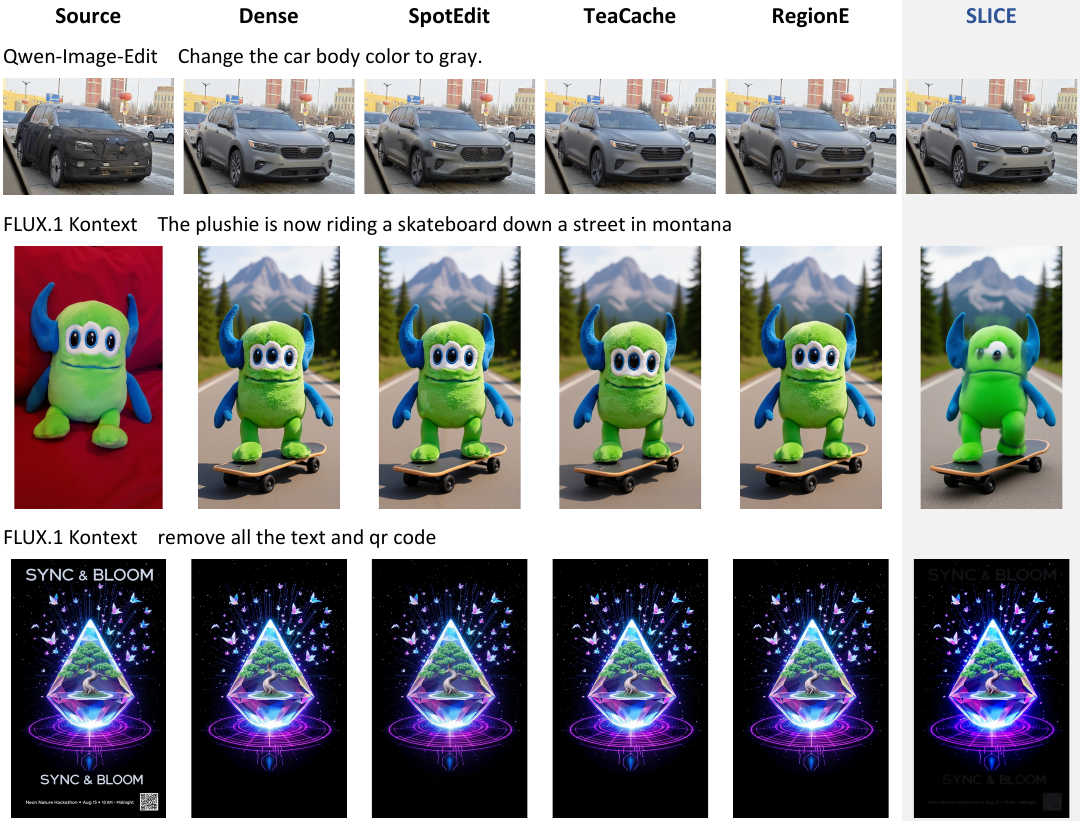}
\captionof{figure}{\textbf{Remaining failures.}
Shape changes, lost details, and incomplete text removal.}
\label{fig:qualitative_failures}
\end{minipage}

\par\medskip
\noindent\begin{minipage}{\linewidth}
\centering
\includegraphics[width=.49\linewidth]{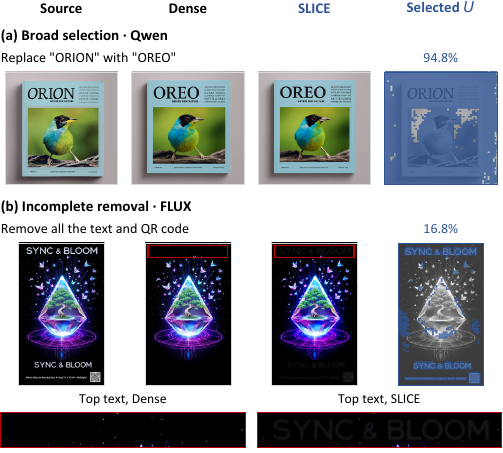}
\captionof{figure}{\textbf{Selection and editing failures.}
(a) A title edit selects $94.8\%$ of tokens, and dense editing changes the bird.
(b) \ours{} leaves text within $U$.
Insets enlarge unaltered regions.}
\label{fig:selection_failures}
\end{minipage}

\clearpage
\section{Additional Related Work}
\label{app:related_extra}
\paragraph{Sparse inference for edited regions.}
SIGE~\citep{sige} caches the feature maps of the unedited input and recomputes only the regions that a user edit changes, for conditional GANs and U-Net diffusion models.
FISEdit~\citep{fisedit} applies this idea to text-to-image editing, where a small prompt change alters a few regions of a generated image, and reuses the cached activations of the original generation elsewhere.
Both methods require precomputed activations of the unedited input and a change region given by the user or by the prompt change.
The instruction editors we study edit a real source image without such a generation, and \ours{} selects the update tokens from the step-0 velocity of the editor itself.

\paragraph{Masked generation.}
LazyDiffusion~\citep{lazydiffusion} generates only the pixels inside a user mask, with a context encoder that summarizes the canvas and a diffusion transformer decoder that runs on the masked tokens.
The cost therefore follows the mask size, but the model is trained for this form and needs the mask as input.
\ours{} needs no training and no mask, and keeps generated and source context tokens in the transformer input.

\paragraph{Velocity differences in flow-based editing.}
FlowEdit~\citep{flowedit} edits real images with a pre-trained text-to-image flow model without inversion, by integrating the difference between the velocities under the target and source prompts.
FlowEdit computes these velocities over all tokens at every step and does not reduce computation.
\ours{} compares velocities only at step~0 and only to select tokens, and the editors we accelerate take the source image as a condition.

\end{document}